%% file: main.tex
\documentclass[10pt,twocolumn,letterpaper]{article}

\usepackage{cvpr}              
\usepackage{amsmath}
\input{preamble}

\definecolor{cvprblue}{rgb}{0.21,0.49,0.74}
\usepackage[pagebackref,breaklinks,colorlinks,allcolors=cvprblue]{hyperref}

\def\confName{CVPR}
\def\confYear{2027}

\title{Separate and Calibrate: Training-Free Same-Object Recognition with MLLMs}

\author{
Deepayan Das$^{1}$ \quad
Massimiliano Mancini$^{1}$ \quad
Davide Talon$^{2}$ \quad
Yiming Wang$^{2}$ \quad
Elisa Ricci$^{1,2}$\\[4pt]
$^{1}$University of Trento, Trento, Italy \qquad
$^{2}$Fondazione Bruno Kessler, Trento, Italy\\
{\tt\small \{deepayan.das, massimiliano.mancini, e.ricci\}@unitn.it} \qquad
{\tt\small \{dtalon, ywang\}@fbk.eu}
}
\begin{document}
\twocolumn[{%
    \renewcommand\twocolumn[1][]{#1}%
    \maketitle
    \thispagestyle{empty}
    \begin{center}
    \includegraphics[width=\linewidth]{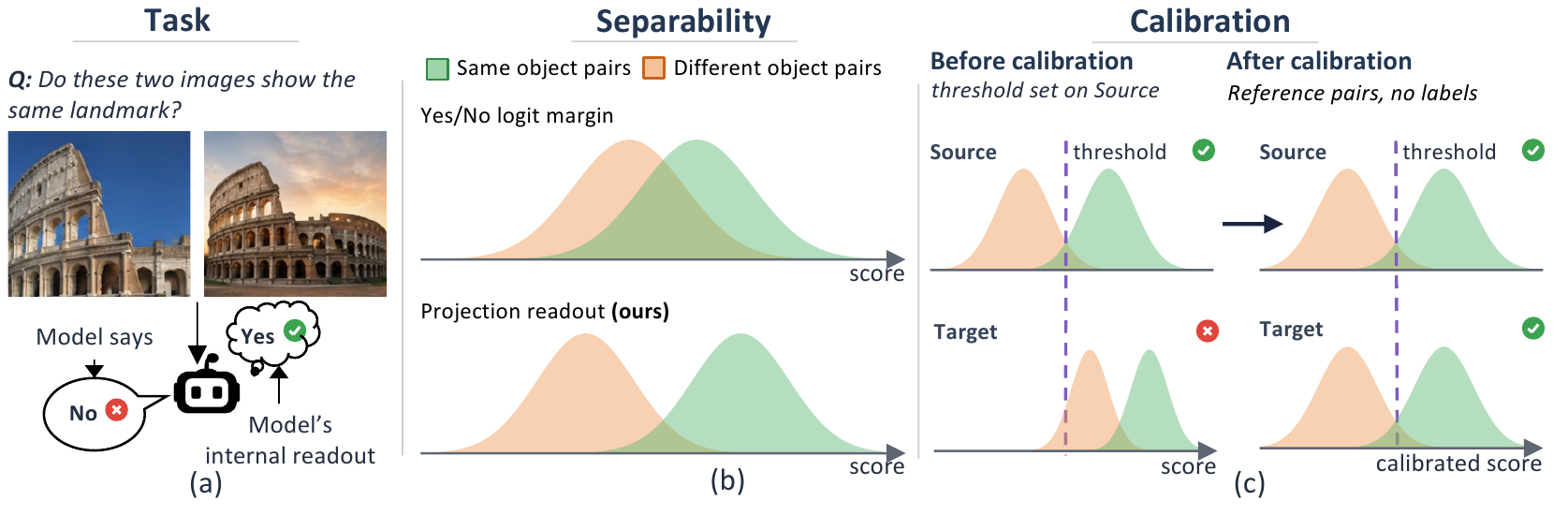}
    \captionof{figure}{\textbf{Delving deeper into same-object recognition.}
\textbf{(a)}~The model answers \emph{no} on a same-object pair, while its residual stream
supports \emph{yes}.
\textbf{(b)}~\emph{Separability.} Where the native yes/no margin ranks pairs poorly, a
discriminative direction in the residual stream ranks them better.
\textbf{(c)}~\emph{Thresholding.} A threshold fitted on one domain is misplaced on another.
Normalizing each score against query-conditioned same- and different-object references puts
all domains on a common scale, on which a single threshold transfers. 
}
    \label{fig:teaser}
    \end{center}
}]
\input{sec/0_abstract}    
\input{sec/1_intro}
\input{sec/2_related_works}
\input{sec/2.5_preliminary}

\input{sec/3_method}
\input{sec/4_results}
\input{sec/5_conclusion}
\clearpage
\input{sec/llm_usage}
{
    \small
    \bibliographystyle{ieeenat_fullname}
    \bibliography{main}
}

\clearpage

\input{sec/X_suppl}

\end{document}

%% file: preamble.tex
\ifdefined\pdfsuppressptexinfo
\else
  \ifdefined\pdfvariable
    \pdfvariable suppressptexinfo=-1
  \fi
\fi

\usepackage{bbold}
\usepackage{multirow,booktabs}
\usepackage{colortbl}
\definecolor{tabBlue}{HTML}{DCE9F7}
\definecolor{tabGreen}{HTML}{E8F5E5}
\definecolor{tabPurple}{HTML}{F1ECF8}
\definecolor{tabYellow}{HTML}{FFF4D6}
\definecolor{premGreen}{HTML}{2E8B45}
\definecolor{premOrange}{HTML}{C8641A}
\definecolor{scoreS}{HTML}{3D4852}
\definecolor{scoreP}{HTML}{C05621}
\definecolor{scoreF}{HTML}{2B6CB0}
\definecolor{premInk}{HTML}{1A202C}
\definecolor{premMuted}{HTML}{4A5568}
\newcommand{\keyswatch}[1]{\textcolor{#1}{\rule[-0.1ex]{1.5ex}{1.2ex}}}
\newcommand{\keysolid}{\textcolor{premInk}{\rule[0.45ex]{2.4ex}{1pt}}}
\newcommand{\keydashed}{\textcolor{premMuted}{\rule[0.45ex]{0.7ex}{1pt}\hspace{0.24ex}\rule[0.45ex]{0.7ex}{1pt}\hspace{0.24ex}\rule[0.45ex]{0.7ex}{1pt}}}

\newcommand{\ourmethod}{\textsc{LaRRC}\xspace} 

\usepackage{wrapfig}


%% file: sec/0_abstract.tex
\begin{abstract}

Multimodal Large Language Models (MLLMs) struggle to tell whether two images depict the same object, a weakness commonly attributed to limited fine-grained perception. This conflates two abilities: \textit{separability}, scoring same-object pairs above different-object pairs, and \textit{thresholding}, placing a decision boundary on that score. We empirically show that fine-tuning MLLMs on image pairs raises accuracy but barely changes AUROC: base MLLMs already separate the two classes well, and most of the fine-tuning gain lies in thresholding. What limits pairwise comparison is therefore largely how the model's decision is read out, rather than what it perceives.
To this end, we propose \ourmethod (\textbf{La}tent \textbf{R}eadout and \textbf{R}eference \textbf{C}alibration), a two-stage training-free approach that addresses both separability and thresholding on a frozen MLLM. The first stage builds a \textit{discriminative readout} that projects the residual stream onto a difference-of-means direction, taken at a layer where the model already commits to a \textit{yes} or \textit{no} answer. This score improves separability where the model's own margin is weak. The second stage addresses thresholding with a \textit{reference-based calibration} that normalizes each score between two query-conditioned references: the query image paired with its mirrored copy and with fixed unrelated images. 
\ourmethod updates no parameters and requires no target labels, target batches, or test-time optimization. 
On FGVQA and NearID, \ourmethod significantly outperforms the native answer of Qwen2.5-VL-3B, InternVL3.5-1B, and Qwen3-VL-4B/8B. Without training, \ourmethod even improves InternVL3.5-1B above its fine-tuned counterpart. Applying \ourmethod on top of fine-tuned models yields further improvement in classification accuracy. Project page: 
\href{https://deepayan137.github.io/papers/same-object-recognition.html}{https://deepayan137.github.io/papers/same-object-recognition.html}
\end{abstract}

%% file: sec/1_intro.tex
\section{Introduction}
\label{sec:intro}


Deciding whether two images depict the same object is central to many applications, such as re-identification~\cite{ye2021deep,li2023clipreid}, change detection~\cite{daudt2018fully,sachdeva2023change}, instance retrieval~\cite{bell2020groknet}, embodied AI~\cite{taioli2025collaborative, zorzi2026benchmarking} and model personalization~\cite{alaluf2024myvlm,nguyen2024yollava,hao2025rap,das2025training,das2026personalizing}. 
While Multimodal Large Language Models (MLLMs) are increasingly applied to this task, recent benchmarks show that they struggle with it and attribute the failures to limited fine-grained perception~\cite{marsili2026same,cvejic2026nearid}, \eg, due to overly coarse training data~\cite{marsili2026same} or to vision encoders that entangle object identity with the background~\cite{cvejic2026nearid}. 
Proposed remedies therefore target perception, through fine-tuning on large-scale image-pair datasets~\cite{marsili2026same} or agentic verification~\cite{guo2026localagent}.

However, a deeper analysis suggests that this explanation overlooks a distinction between two abilities (\cref{sec:preliminary:analysis}). First, a correct decision requires \textit{separability}: scoring same-object pairs above different-object pairs. Second, it requires \textit{thresholding}: placing a decision boundary on that score. The two can fail independently, as a model may rank pairs correctly yet misplace its boundary. \Cref{fig:teaser}(a) shows such a case: the model answers \textit{no} for a same-object pair, while its residual stream supports \textit{yes}. Attributing MLLM failures to perception implicitly blames separability, yet prior work has not measured which ability actually falls short. 

We therefore measure the two abilities separately. AUROC isolates separability, being threshold-independent, while accuracy reflects the final decision, which requires both. On the models of~\cite{marsili2026same}, our preliminary analysis (\cref{fig:premise}) shows that the native yes/no margin ranks pairs at AUROC $0.9357$, yet the model's own decision boundary at $0$ yields only $73.70\%$ accuracy. An oracle threshold (using the benchmarks' own test labels) raises this to $83.95\%$, recovering $77\%$ of $13.3$-point gain from pairwise fine-tuning without changing any parameter. Base MLLMs thus already separate same- and different-object pairs well, and most of the fine-tuning gain lies in thresholding. Thus, it is largely how a model's decision is read out, rather than what it perceives, that limits pairwise comparisons. This raises our core question: \textit{Can we improve both separability and thresholding without training, by changing only the readout of the frozen model?}

To answer this question, we propose \textbf{\ourmethod} (\textbf{La}tent \textbf{R}eadout and \textbf{R}eference \textbf{C}alibration), a two-stage training-free readout for same-object recognition with frozen MLLMs. We adopt a \textit{source-to-target} setting. A small labeled source set is used to build the readout, which is then applied unchanged to target benchmarks from other domains without using any target labels or aggregate statistics.
\textit{Separability} is hard to expose because the native \textit{yes}/\textit{no} tokens are a narrow channel for subtle, instance-level evidence. The first stage of \ourmethod therefore reads the decision along a \textit{discriminative direction} in the residual stream, computed once on the source set as the difference between the mean activations of same- and different-object pairs~\cite{li2023iti}.
\textit{Thresholding} is hard because no single global threshold fits all queries. The second stage of \ourmethod compares each query image against two references: its mirrored copy (same object) and a few fixed unrelated images (different objects). Normalizing each score between them puts all domains on a common scale, so that a single threshold fitted on the source set transfers to the targets (Fig.~\ref{fig:teaser}(c)).

We evaluate \ourmethod on FGVQA~\cite{marsili2026same} and NearID~\cite{cvejic2026nearid} with four MLLMs. On FGVQA, where base separability is already high, it improves accuracy over the native answer by 6.5 and 11.9 points for Qwen2.5-VL-3B and InternVL3.5-1B, respectively. With InternVL3.5-1B, \ourmethod even surpasses the model fine-tuned on the same dataset ($79.15\%$ vs.\ $69.87\%$). On the fine-tuned models, \ourmethod adds a further 1.4 and 10.7 points. With Qwen3-VL-4B it reaches $90.77\%$; this exceeds the $87.55\%$ reported for the agentic LocalAgent~\cite{guo2026localagent}, though under a different prompt and harness, where our native baseline already scores $86.72\%$. On NearID, where base separability is lower, \ourmethod raises the AUROC of Qwen3-VL-4B and Qwen3-VL-8B from 0.756 to 0.805 and from 0.724 to 0.780.

In summary, our \textbf{contributions} are: 
\begin{itemize}
    \item We decompose same-object recognition with MLLMs into \textit{separability} and \textit{thresholding}, and show that most of the fine-tuning gain lies in thresholding.
    \item We propose \ourmethod, a training-free readout that calibrates a discriminative score against query-conditioned references, so that a source-fitted threshold transfers.
    \item We show that the readout direction outperforms the model's own margin under the same calibration, and improves separability under a weak margin.
    \item \ourmethod achieves significant gains over the native answer of four MLLMs on two benchmarks, surpassing a fine-tuned model without parameter updates or target data.
\end{itemize}

%% file: sec/2_related_works.tex
\section{Related work} \label{sec:sota}
\noindent\textbf{Same-object comparison with MLLMs.}
Multi-image benchmarks report that MLLMs handle instance-level comparison poorly: they match coarse semantics but miss the fine-grained details that distinguish two similar objects~\cite{fu2024blink,tong2024eyes,li2024naturalbench,wang2025muirbench}. FGVQA~\cite{marsili2026same} isolates this ability across six domains, asking 
whether 
two images depict the same instance. 
NearID~\cite{cvejic2026nearid} studies it in 
a generative-evaluation setting, where 
background similarity acts as a shortcut. Both attribute the failure to perception. Proposed remedies include fine-tuning on large pairwise corpora~\cite{marsili2026same}, agentic verification with additional queries over image regions~\cite{guo2026localagent}, multi-image instruction tuning~\cite{jiang2024mantis}, and dedicated image encoders~\cite{cvejic2026nearid}. Each adds capacity or inference-time compute to change perception. In contrast, \ourmethod keeps the model frozen and changes only how its decision is read out, disentangling separability and thresholding. 

\vspace{2pt}
\noindent\textbf{Representation steering.}
Steering methods control model behavior at inference time by editing hidden activations, as an alternative to fine-tuning or prompt tuning. They build on the hypothesis that high-level concepts are encoded as directions in activation space~\cite{park2024linear}, so that moving activations along such a direction shifts behavior towards or away from the concept~\cite{li2023iti,zou2023RePE}. A common way to obtain a direction is the difference between the mean activations of positive and negative examples~\cite{rimsky2024steering,marks2023geometry}. Adding this vector to hidden activations has been used to steer truthfulness~\cite{li2023iti} and refusal~\cite{arditi2024refusal}, and to mitigate hallucination in VLMs~\cite{liu2025latsteer,su2025actsteer}.
We use the same direction, but as a readout rather than an intervention: we project hidden representations onto it to obtain a more discriminative score. 

\vspace{2pt}
\noindent\textbf{Calibration without target labels.}
A frozen model's decision threshold does not always transfer across tasks and domains, as its outputs can be biased by the prompt and the input distribution~\cite{zhao2021calibrate,fei2023mitigating,farina2024frustratingly}. Training-free calibration methods correct such biases at inference time. Contextual Calibration~\cite{zhao2021calibrate} estimates the bias from content-free inputs and adjusts the output label probabilities, while Domain-Context Calibration~\cite{fei2023mitigating} uses random in-domain text to estimate domain-dependent biases. Batch Calibration~\cite{zhou2024batch} instead subtracts the mean score over a batch of test inputs, which requires a test batch and assumes it is approximately class-balanced.
Unlike these methods, \ourmethod calibrates each test item on its own, against two references: the query image paired with its mirrored copy and with a few fixed unrelated images. A threshold fitted on the source set then transfers across domains without target labels. 

%% file: sec/2.5_preliminary.tex
\section{Preliminary}
\label{sec:preliminary}
This section formalizes same-object recognition with MLLMs (Sec.~\ref{sec:preliminary:problem}) and analyzes where frozen MLLMs fail, separating ranking from threshold errors (Sec.~\ref{sec:preliminary:analysis}). 

\subsection{Problem formulation}\label{sec:preliminary:problem}
In binary pairwise comparison, a Multimodal Large Language Model receives two images $I_a$ and $I_b$ and is asked whether they depict the same object or not, producing \texttt{Yes} in the first case and \texttt{No} in the latter. An MLLM typically comprises a vision encoder $f_{\mathrm{enc}}$, a projector $f_{\mathrm{proj}}$, and a language model $f_{\mathrm{LLM}}$. The vision encoder and projector map the input images into the language model's token space, while the question $q$ (\eg, \texttt{Do these two images show a bird of the same species?}; all six are listed in App.~\ref{app:prompt}) is represented using its corresponding token embeddings. 
For a pair $x=(I_a,I_b)$, the
resulting input sequence is:
\begin{equation}
z(x,q) = \left[f_{\mathrm{proj}}(f_{\mathrm{enc}}(I_a))\;|\;f_{\mathrm{proj}}(f_{\mathrm{enc}}(I_b))
\;|\;e(q)\right],
\end{equation}
where $|$ denotes token concatenation.
The sequence $z(x,q)$ is then processed by $f_{\mathrm{LLM}}$ to produce the final output. Let $h_l(x)\in\mathbb{R}^d$ denote the hidden representation at layer $l$, extracted at the final prompt-token
position (\ie, the one encoding the answer). The model's native output token distribution is obtained from the final layer $L$ as:
\begin{equation}
q(x) = \operatorname{softmax}\left(W_{\mathrm{lm}}\operatorname{LN}(h_L(x))\right),
\end{equation}
where $W_{\mathrm{lm}}$ denotes the language model's output projection and $\mathrm{LN}$ its final normalization, which is RMSNorm~\cite{zhang2019rmsnorm} in every model we evaluate. This full-vocabulary distribution is used as a starting point to generate the response. 
FGVQA and NearID use \emph{reasoning-first} prompts, which output the final answer only after a reasoning trace (App.~\ref{app:reproduction}). However, we 
will use an \emph{answer-first} prompt throughout: the latter  requests the \textsc{yes}/\textsc{no} answer before any reasoning, so the position at which $h_L(x)$ is read is also where the model emits its answer. From this choice, given a pair $x$ we can define the model native margin for same object recognition, $s(x)$, as\footnote{Note that we omit casing variants of \texttt{yes} and \texttt{no} for simplicity.}:
\begin{equation}
\label{eq:native}
    s(x) = q(x)_\texttt{yes} - q(x)_\texttt{no},
\end{equation}
where $q(x)_v$ is the probability mass on answer token $v$. Eq.~\eqref{eq:native} is stated on probabilities because it defines the decision; the logit form it takes, which is what every AUROC we report for $s$ is computed from, is given in App.~\ref{app:margin_def}. {The answer is \texttt{yes} if $s(x)>\omega$ and \texttt{no} otherwise. $\omega$ is a threshold whose value is considered to be $0$ in previous work \cite{cvejic2026nearid,marsili2026same}.} 
To improve the MLLM, we assume access to labeled source data $\mathcal{D}$. The method is then evaluated on separate target benchmarks, for which no
labels or aggregate statistics are available.


\begin{figure}[t]
\centering
\includegraphics[width=\columnwidth]{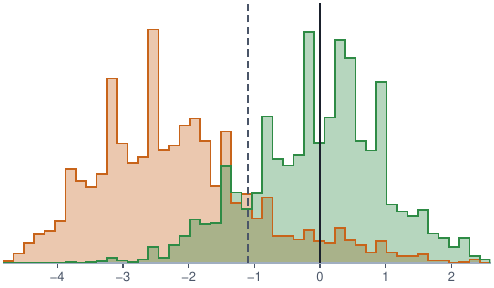}
\vspace{-20pt}
\caption{\textbf{Difference in margin between pairs.} \keyswatch{premGreen}~same-object pairs, \keyswatch{premOrange}~different-object pairs; \keysolid~ is the model's boundary at $\omega=0$, \keydashed~ is the oracle threshold. Qwen2.5-VL-3B's own
yes/no margin on FGVQA separates same- from different-object pairs at macro AUROC
$0.9357$, yet its own boundary at $0$ gives $73.70\%$ accuracy. The oracle threshold,  gives an improvement of $+10.25\%$ in accuracy, 
with no
parameter changed.}
\label{fig:premise}
\end{figure}

\vspace{2pt}
\subsection{Preliminary Analysis}
\label{sec:preliminary:analysis}
We first investigate how a frozen MLLM performs on same-object recognition based on the values of $s(x)$ and the relative threshold $\omega$. 
We prompt Qwen2.5-VL-3B with all $6{,}000$ FGVQA pairs~\cite{marsili2026same}, balanced between same- and different-object pairs, and record its native margin $s(x)$. 
We evaluate this score with \texttt{macro AUROC}, which measures how well it ranks same-object above different-object pairs regardless of the threshold, and with \texttt{accuracy}, which depends on both ranking and the value of the threshold $\omega$. 

The native margin ranks pairs well but yields much lower accuracy 
when $\omega=0$: macro AUROC is $0.9357$, while accuracy is $73.70\%$ (Fig.~\ref{fig:premise}). To assess threshold placement, we set $\omega$ to an \emph{oracle threshold}, \ie, the global threshold that maximizes the accuracy given the benchmark labels of the test set. Note that this is an upper bound, 
not a threshold available at deployment. With such oracle, the accuracy rises to $83.95\%$ without modifying the model, recovering $77\%$ {of the $13.30$-point gain from TWIN fine-tuning in our reproduction ($12.63$ between the published numbers)}. 
This analysis shows that \textit{many of the model's errors come from its decision boundary rather than its ranking}.

However, ranking quality also varies across models and benchmarks. Across the seven configurations evaluated in Sec.~\ref{sec:results}, native-margin macro AUROC ranges from $0.9837$ for Qwen3-VL-4B on FGVQA (Tab.~\ref{tab:fgvqa_main}) to $0.7242$ for Qwen3-VL-8B on NearID (Tab.~\ref{tab:nearid}). The benefit of reading intermediate representations instead of the native margin varies accordingly, from $-0.001$ macro AUROC in the near-ceiling configuration to $+0.055$ in the weakest one. Thus, the relative importance of separability and threshold placement depends on the model and benchmark: a successful approach must address both.

%% file: sec/3_method.tex
\section{Method}
\label{sec:method}
\begin{figure*}[t]
\centering
\includegraphics[width=\textwidth]{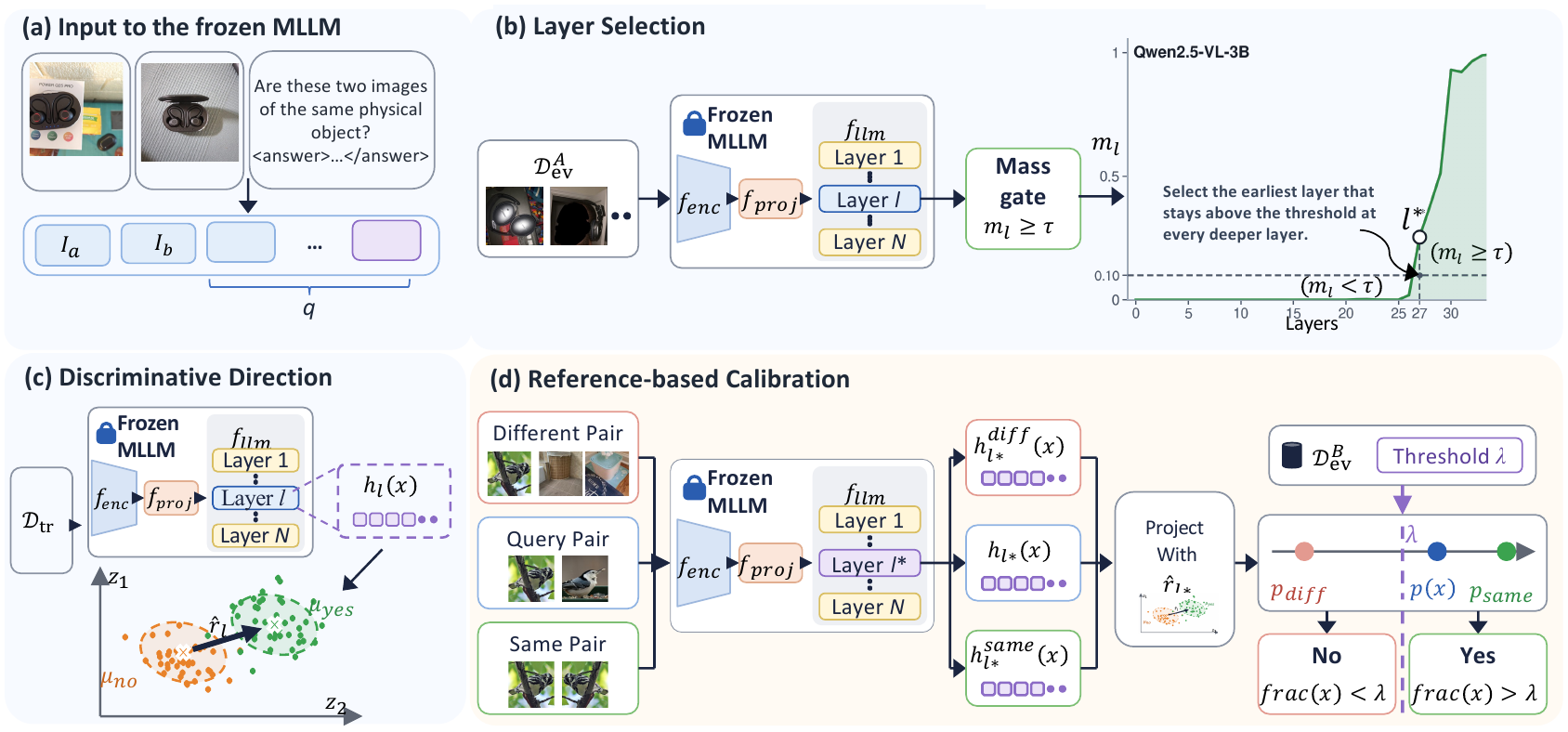}
\vspace{-15pt}
\caption{\textbf{\ourmethod with the two-stage training-free readout.}
(a)~Input sequence to the frozen MLLM. \textbf{\textit{Stage~1: discriminative readout}} (b,c), once per model.
(b)~The layer is chosen on $\mathcal{D}^{A}_{\mathrm{ev}}$ as the shallowest layer from which the answer-token mass stays above $\tau$ (Eq.~\eqref{eq:stable_layer_selection}). (c)~$\hat r_l$ is the normalized difference of the class means of same- and
different-object pairs on $\mathcal{D}_{\mathrm{tr}}$ (Eq.~\eqref{eq:rsig}).
\textbf{\textit{Stage~2: reference-based calibration}} (d), per test pair: the query score is
calibrated against a mirrored same-object reference and $k=2$ fixed different-object
references (Eqs.~\eqref{eq:anchors}--\eqref{eq:frac}), and the \emph{calibrated} score is
compared with $\lambda$, fitted once on $\mathcal{D}^{B}_{\mathrm{ev}}$.}
\label{fig:method}
\end{figure*}

The preliminary analysis (\cref{sec:preliminary:analysis}) shows that frozen MLLMs often rank pairs well but misplace their decision boundary, and that ranking quality itself varies across models and benchmarks. A better readout must therefore address both separability and thresholding. \ourmethod does so in two stages, without updating the model or using target labels (\cref{fig:method}). The \textit{discriminative readout} (\cref{sec:rsig}) projects the residual stream onto a difference-of-means direction, at a layer selected by the model's answer-token mass. The \textit{reference-based calibration} (\cref{sec:frac}) then normalizes each score between two references: the query image paired with its mirrored copy and with fixed unrelated images, 
so that a single threshold 
transfers across domains.

\subsection{Stage 1: Discriminative readout}
\label{sec:rsig}
Intermediate layers may separate same- from different-object pairs better than the output layer. Stage~1 therefore selects a layer at which to read the answer and estimates a discriminative direction there, giving a scalar score per pair. 
We split the labeled source set $\mathcal{D}$ into three disjoint subsets: $\mathcal{D}^{A}_{\mathrm{ev}}$ for layer selection, $\mathcal{D}_{\mathrm{tr}}$ for direction estimation, and $\mathcal{D}^{B}_{\mathrm{ev}}$ for threshold calibration (\cref{sec:frac}), so that the threshold is never fitted on the data used to select the layer. 

\vspace{2pt}
\noindent\textbf{Reading intermediate outputs.} 
Following the logit lens~\cite{belrose2023eliciting}, we decode the hidden representation $h_l(x)$ at any layer $l$ with the model's output head:
\[
q_l(x) = \mathrm{softmax}\bigl(W_{\mathrm{lm}}\,\mathrm{LN}(h_l(x))\bigr),
\]
where $q_l(x)$ is the output token distribution at layer $l$. The same output projection $W_{\mathrm{lm}}$ and normalization $\mathrm{LN}$ as in \cref{sec:preliminary:problem} are applied at every layer, so $q_l(x)$ equals the native distribution $q(x)$ at the final layer $l=L$. 
Under the answer-first prompt, $q_l(x)_\texttt{yes}$ and $q_l(x)_\texttt{no}$ are the probability masses that layer $l$ assigns to the two answers. 

\vspace{2pt}
\noindent\textbf{Constraining layer selection with answer-token mass.} 
Selecting the layer with the highest AUROC is intuitive, since this stage addresses separability, but it requires labeled in-distribution data, which may be unavailable. 
We instead use a label-free signal: a layer is a reliable readout once the model has begun to form its answer there, which shows as probability mass on the answer tokens. 


We estimate this mass at each layer $l$ on $\mathcal{D}^{A}_{\mathrm{ev}}$ as
\begin{equation}
    m_l =
    \mathbb{E}_{x\in \mathcal{D}_{\mathrm{ev}}^A}
    \left[q_l(x)_\mathtt{yes} + q_l(x)_\mathtt{no}\right].
    \label{eq:mass_gate}
\end{equation}
Two obvious choices both fail. The layer of maximal mass, $\arg\max_l m_l$, reads too deep: visual information reaches the final token position around mid-depth, where the answer first becomes decodable, and later layers add little visual information~\cite{zhang2025cross,kaduri2025s}. The first layer to cross the threshold reads too early, since the mass can fluctuate and one crossing does not mean the answer is stably formed. 
We therefore select the shallowest layer from which the answer-token mass remains above a threshold \(\tau\) at every subsequent layer:
\begin{equation}
    l^{*} =
    \min\left\{
        l : m_{l'} \geq \tau
        \text{ for all } l'\geq l
    \right\},
    \label{eq:stable_layer_selection}
\end{equation}
where we set $\tau=0.10$ 
for all models and benchmarks, motivated by the low mass observed at shallow layers (sensitivity analysis in App.~\ref{app:gate_sensitivity}). 


\vspace{2pt}
\noindent\textbf{Discriminative direction estimation and projection.}
Once the layer is selected, we could score pairs with the margin of \cref{eq:native} computed at layer $l^*$. However, this margin is confined to a single direction: the one the output head assigns to the \textsc{yes}/\textsc{no} tokens, which is fixed by the model's token embeddings rather than estimated for the task. We instead estimate the direction from the data, following prior work in which the difference between mean activations of positive and negative examples yields an effective direction for a binary concept \cite{rimsky2024steering,arditi2024refusal}.
Given a layer $l$, we estimate the direction $\hat r_l$ from \(\mathcal{D}_{\mathrm{tr}}\), using the difference between the mean activations of \texttt{yes} and \texttt{no} pairs:
\begin{equation}
  \hat r_{l} \;=\; \frac{\mu^{l}_{\texttt{yes}}-\mu^{l}_{\texttt{no}}}{\big\lVert \mu^{l}_{\texttt{yes}}-\mu^{l}_{\texttt{no}}\big\rVert},
  \qquad
  \mu^{l}_{v}=\frac{1}{|\mathcal{D}^{v}_{\mathrm{tr}}|}
              \sum_{x\in\mathcal{D}^{v}_{\mathrm{tr}}} h_l(x),
  \label{eq:rsig}
\end{equation}
where \(v\in\{\texttt{yes},\texttt{no}\}\), corresponding to same-object and different-object pairs, respectively, and \(\mathcal{D}^{v}_{\mathrm{tr}}\) denotes the subset of the source training pool with label \(v\). 

Each pair is then scored by its projection: 
\begin{equation}
  p(x) = p_{l^*}(x)\;=\;\hat r_{l^*}^{\top}h_{l^*}(x).
  \label{eq:proj}
\end{equation}
As we show in App.~\ref{app:margin}, this scalar score matches the answer-token margin on separability where the margin already ranks well, and improves on it where it does not. 


\subsection{Stage 2: Reference-based calibration}
\label{sec:frac}

The direction and layer are fixed once estimated. However, the projection scores \(p(x)\) (\cref{eq:proj}) shift across queries and domains, so a single threshold on their absolute values does not transfer. We therefore express each score relative to two reference comparisons built from the query image itself, one depicting the same object and one depicting different objects. These references give a query-conditioned scale.

Given a query pair \(x=(I_a,I_b)\), we build a same-object reference by pairing the query image \(I_a\) with its horizontal flip, which depicts the same object by construction, and different-object ones by pairing \(I_a\) with fixed source images:
\begin{equation}
  p_{\mathrm{same}}(x) = p\big(I_a,\,\mathrm{flip}(I_a)\big),
  \qquad
  p_{\mathrm{diff}}(x) = \frac{1}{k}\sum_{j=1}^{k} p\big(I_a,\,g_j\big),
  \label{eq:anchors}
\end{equation}
where \(g_1,\dots,g_k\) are reference images drawn from \(\mathcal{D}_{\mathrm{tr}}\), fixed in advance and shared across all queries. We use \(k=2\), which gives the best trade-off between accuracy and computation on \(\mathcal{D}^{A}_{\mathrm{ev}}\) (App.~\ref{app:kdiff}). App.~\ref{app:psame} compares alternative same-object transforms. Although the reference images are shared across queries, their scores remain conditioned on the query image \(I_a\). Building both references from \(I_a\) makes \(\mathrm{frac}\) asymmetric in the pair: conditioning on one image keeps the interval query-specific at \(k+1\) extra passes, and symmetrizing over both orderings would double that cost. We follow each benchmark's own pair ordering. 

We then normalize the pair's score between them:
\begin{equation}
  \mathrm{frac}(x) \;=\;
  \frac{p(x)-p_{\mathrm{diff}}(x)}
       {p_{\mathrm{same}}(x)-p_{\mathrm{diff}}(x)}.
  \label{eq:frac}
\end{equation}
The resulting score indicates where the original pair lies relative to its two references: zero corresponds to the different-object reference, and one to the same-object reference. 

We obtain the final prediction by applying a single threshold \(\lambda\) to the calibrated score:
\begin{equation}
  \hat y(x) \;=\; \mathbb{1}\!\left[\mathrm{frac}(x) > \lambda\right],
  \label{eq:rule}
\end{equation}
where the threshold \(\lambda\) is fitted once on \(\mathcal{D}^{B}_{\mathrm{ev}}\) and shared across all target domains.
At test time, each item is scored on its own, without a batch of target examples or their labels. 
The references cost one same-object and \(k\) different-object comparisons per query image.

%% file: sec/4_results.tex
\section{Experiments and Results}
\label{sec:results}

We evaluate \ourmethod on two pairwise image-comparison benchmarks, NearID~\cite{cvejic2026nearid} and FGVQA~\cite{marsili2026same}. Our experiments address three questions: (i) whether reference-based calibration gives decision thresholds that transfer from source to target domains (Secs.~\ref{sec:fgvqa_results} and~\ref{sec:nearid_results}), 
(ii) whether the projection ranks pairs better than the native margin $s(x)$ when the latter is weak (Secs.~\ref{sec:fgvqa_results} and~\ref{sec:nearid_results}), and (iii) whether the direction itself matters for calibrated transfer (Sec.~\ref{sec:readout_analysis}).
%
%
\begin{table*}[t]
\centering
\setlength{\tabcolsep}{8.5pt}
\renewcommand{\arraystretch}{1.15}
\setlength{\aboverulesep}{0pt} 
\setlength{\belowrulesep}{0pt}
\caption{\textbf{FGVQA results (\%).} Accuracy by source and macro average, with macro AUROC. $\dag$: results reported in prior work using the original FGVQA prompt; all other rows are our evaluations under the answer-first prompt, so $\dag$ rows differ in both prompt and harness and are not controlled comparisons (App.~\ref{app:reproduction}). Native margin uses $s(x)$ for macro AUROC and its zero-threshold decision for accuracy. Projection reports macro AUROC of the uncalibrated score $p_{l^*}$; \ourmethod reports accuracy and macro AUROC after reference-based calibration. Best accuracy and macro AUROC within each model block are highlighted.}

\label{tab:fgvqa_main}
\footnotesize
\begin{tabular}{llrrrrrrrr}
\toprule
& & \multicolumn{6}{c}{Accuracy (\%) by source $\uparrow$} & & \\
\cmidrule(lr){3-8}
Model & Method & CUB & ILIAS & Landm. & MET & INQ. & TWIN & \textsc{Mean} $\uparrow$ & mAUROC $\uparrow$ \\
\midrule
\cellcolor{tabBlue}
 & Reported$^{\dag}$~\cite{marsili2026same} & 84.0 & 54.5 & 79.5 & 81.6 & 74.4 & 70.4 & 74.07 & -- \\
\cellcolor{tabBlue} & Native margin ($s$)                      & \textbf{87.90} & 53.20 & 75.30 & 85.30 & 66.50 & 74.00 & 73.70 & 0.9357 \\
\cellcolor{tabBlue} & Projection ($p_{l^{*}}$)              & -- & -- & -- & -- & -- & -- & -- & \textbf{0.9359} \\
\cellcolor{tabBlue}\multirow{-4}{*}{Qwen2.5-VL-3B} & \textbf{+ \ourmethod} ($l^{*}{=}27$)               & 78.60 & \textbf{67.90} & \textbf{89.00} & \textbf{85.90} & \textbf{83.60} & \textbf{76.10} & \textbf{80.18} & 0.9274 \\
\midrule
\cellcolor{tabBlue}
 & Reported$^{\dag}$~\cite{marsili2026same} & 92.5 & 79.9 & 80.8 & 85.4 & \textbf{92.7} & \textbf{88.9} & 86.70 & -- \\
\cellcolor{tabBlue} & Native margin ($s$)                      & \textbf{93.50} & 82.20 & 79.40 & \textbf{86.50} & \textbf{92.70} & 87.70 & 87.00 & 0.9529 \\
\cellcolor{tabBlue} & Projection ($p_{l^{*}}$)              & -- & -- & -- & -- & -- & -- & -- & \textbf{0.9532} \\
\cellcolor{tabBlue}\multirow{-4}{*}{\;\;+ TWIN (FT)} & \textbf{+ \ourmethod} ($l^{*}{=}26$)               & 92.50 & \textbf{87.30} & \textbf{84.50} & 86.20 & 92.60 & 87.30 & \textbf{88.40} & 0.9472 \\
\midrule
\cellcolor{tabGreen}
 & Reported$^{\dag}$~\cite{marsili2026same} & 56.1 & 60.0 & 54.1 & 73.9 & 80.4 & 67.2 & 65.28 & -- \\
\cellcolor{tabGreen} & Native margin ($s$)                      & 72.90 & 53.20 & 55.90 & 70.40 & \textbf{84.40} & 66.50 & 67.22 & 0.8909 \\
\cellcolor{tabGreen} & Projection ($p_{l^{*}}$)              & -- & -- & -- & -- & -- & -- & -- & \textbf{0.9105} \\
\cellcolor{tabGreen}\multirow{-4}{*}{InternVL3.5-1B} & \textbf{+ \ourmethod} ($l^{*}{=}18$)               & \textbf{83.10} & \textbf{68.90} & \textbf{84.00} & \textbf{85.70} & 80.70 & \textbf{72.50} & \textbf{79.15} & 0.8889 \\
\midrule
\cellcolor{tabGreen}
 & Reported$^{\dag}$~\cite{marsili2026same} & 62.6 & \textbf{73.2} & 57.2 & 77.6 & 76.0 & 73.0 & 69.93 & -- \\
\cellcolor{tabGreen} & Native margin ($s$)                      & 72.80 & 56.60 & 58.60 & 74.40 & \textbf{84.50} & 72.30 & 69.87 & 0.8987 \\
\cellcolor{tabGreen} & Projection ($p_{l^{*}}$)              & -- & -- & -- & -- & -- & -- & -- & \textbf{0.9098} \\
\cellcolor{tabGreen}\multirow{-4}{*}{\;\;+ TWIN (FT)} & \textbf{+ \ourmethod} ($l^{*}{=}17$)               & \textbf{85.50} & 71.00 & \textbf{84.60} & \textbf{85.20} & 83.40 & \textbf{73.50} & \textbf{80.53} & 0.8928 \\
\midrule
\cellcolor{tabPurple}
 & Reported$^{\dag}$~\cite{guo2026localagent}  & 89.6 & 89.2 & 50.9 & 54.0 & 87.9 & \textbf{89.1} & 76.78 & -- \\
\cellcolor{tabPurple} & CoT-RFT$^{\dag}$~\cite{guo2026localagent}   & 84.4 & 84.4 & 75.7 & 76.9 & 92.3 & 86.6 & 83.38 & -- \\
\cellcolor{tabPurple} & LocalAgent$^{\dag}$~\cite{guo2026localagent}& \textbf{93.2} & 82.7 & 87.3 & \textbf{86.7} & 94.9 & 80.5 & 87.55 & -- \\
\cellcolor{tabPurple} & Native margin ($s$)                      & 90.90 & 81.10 & 87.60 & 78.80 & 94.80 & 87.10 & 86.72 & \textbf{0.9837} \\
\cellcolor{tabPurple} & Projection ($p_{l^{*}}$)              & -- & -- & -- & -- & -- & -- & -- & 0.9823 \\
\cellcolor{tabPurple}\multirow{-6}{*}{Qwen3-VL-4B} & \textbf{+ \ourmethod} ($l^{*}{=}22$)               & 91.90 & \textbf{93.60} & \textbf{90.40} & 85.20 & \textbf{95.70} & 87.80 & \textbf{90.77} & 0.9798 \\
\bottomrule
\end{tabular}
\end{table*}

 \vspace{2pt}
\noindent\textbf{Models and datasets.}
We evaluate Qwen3-VL-4B and Qwen3-VL-8B on NearID, and Qwen2.5-VL-3B, Qwen3-VL-4B and InternVL3.5-1B on FGVQA. On FGVQA, we additionally evaluate the TWIN-finetuned checkpoints released with~\cite{marsili2026same}. FGVQA contains 6,000 balanced pairs from six sources: CUB~\cite{cub}, Google Landmarks~\cite{landmarks}, ILIAS~\cite{ilias}, INQUIRE~\cite{inquire}, MET~\cite{met}, and TWIN~\cite{marsili2026same}. NearID contains 25,438 pairs across 500 reference instances, with a positive-pair rate of 22.7\%; each reference is compared against near-identity distractors from seven generators. For NearID, we use its training split as the source pool, disjoint from the evaluation split. For FGVQA, we draw the source pool from TWIN's training split, which is disjoint from all six evaluation sources. On FGVQA, the source pools contain 2{,}048 pairs for $\mathcal{D}_{\mathrm{tr}}$, with 1{,}024 per class, and 1{,}024 pairs each for $\mathcal{D}^{A}_{\mathrm{ev}}$ and $\mathcal{D}^{B}_{\mathrm{ev}}$. On NearID, they contain 5{,}285, 2{,}576 and 2{,}583 pairs, drawn from 700, 350 and 350 instances, respectively. The direction is stable to the pool size: reducing the NearID fitting pool to 2{,}048 pairs changes macro AUROC by only 0.0007.

\vspace{2pt}\noindent\textbf{Evaluation protocol.}
We report AUROC for ranking and the corresponding accuracy measure for threshold-dependent decisions: raw accuracy on FGVQA and balanced accuracy on NearID {where the low positive rate would otherwise reward always answering \texttt{no}}. For NearID, we additionally report the benchmark's same-instance success rate (SSR) and pairwise accuracy (PA). Every metric is computed per source and then averaged over the six FGVQA sources and the seven NearID distractor generators. We fit $\lambda$ to the metric reported for each benchmark, while  
layer selection uses the label-free answer-token gate of Eq.~\eqref{eq:stable_layer_selection} for every benchmark and model. Further details are given in App.~\ref{app:margin_def} and App.~\ref{app:layer_selection}.  

\subsection{Reference-based calibration on FGVQA}
\label{sec:fgvqa_results}

Table~\ref{tab:fgvqa_main} reports results across the six FGVQA sources. Published results ($\dag$) are reported from their respective papers, which use the original \texttt{lmms-eval} FGVQA prompt. That prompt is reasoning-first, whereas all our evaluations use the answer-first prompt of Sec.~\ref{sec:preliminary:problem}, so published and reported numbers are not controlled for prompting or evaluation harness.
Appendix~\ref{app:reproduction} quantifies it: switching to the answer-first prompt changes macro accuracy by only $-0.23$ to $+1.99$ percentage points across the five configurations, but has a substantially larger effect on the distribution of accuracy across sources. Our primary comparisons are therefore between the native margin, projection, and \ourmethod, evaluated on identical items under the same prompt.

Across all five model configurations, \ourmethod improves macro accuracy over the native margin. For the base models, accuracy increases from 73.70\% to 80.18\% for Qwen2.5-VL-3B and from 67.22\% to 79.15\% for InternVL3.5-1B. The gains also hold for their TWIN-finetuned counterparts, increasing accuracy from 87.00\% to 88.40\% and from 69.87\% to 80.53\%, respectively. For Qwen3-VL-4B, accuracy increases from 86.72\% to 90.77\%. Notably, Qwen3-VL-4B with \ourmethod also exceeds the 87.55\% reported for LocalAgent, an RL-trained agentic approach that uses tool calling and verification. Although this is not a controlled comparison due to the different prompting and evaluation setups, it illustrates that a reference-calibrated readout on a frozen model can outperform a substantially more elaborate agentic approach in accuracy. The TWIN-finetuned results further show that \ourmethod remains useful even after task-specific fine-tuning, although these configurations are not independent transfer ones because the checkpoints were trained on TWIN, which also supplies the readout and calibration data.

The source-wise results show that the gains are not uniform. For Qwen2.5-VL-3B, \ourmethod improves accuracy by 14.7 and 17.1 percentage points on ILIAS and INQUIRE, respectively, but decreases it by 9.3 points on CUB. That deficit is one of threshold placement, not separability: the two scores rank CUB pairs almost identically (AUROC $0.9829$ against $0.9841$; App.~\ref{app:threshold}). For InternVL3.5-1B, gains reach 28.1 points on Landmarks and 15.3 points on MET. These differences show that reference calibration can substantially alter decisions across sources, with the magnitude and direction of the effect depending on the source.

The macro AUROC results help distinguish the contributions of the two stages. The uncalibrated projection matches or exceeds the native margin in four of the five configurations, with gains of 0.0196 and 0.0111 for the two InternVL3.5-1B checkpoints. For the Qwen2.5-VL-3B configurations, the differences are negligible (at most 0.0003), while Qwen3-VL-4B shows a decrease of 0.0014. Applying reference calibration then reduces macro AUROC by 0.0025--0.0216 across configurations. Thus, the ranking loss arises primarily from calibration rather than from the discriminative direction. Nevertheless, the calibrated scores yield higher accuracy under the source-calibrated threshold, illustrating the distinction between ranking pairs and transferring a decision boundary across sources (\cref{sec:readout_analysis}).

Finally, threshold transfer remains imperfect. Relative to fitting a threshold directly on benchmark labels, using the TWIN-calibrated threshold reduces accuracy by 7.7 percentage points for Qwen2.5-VL-3B and 2.7 points for InternVL3.5-1B. This oracle-threshold gap indicates remaining scope for improving cross-source calibration. 

\subsection{Discriminative readout on NearID}
\label{sec:nearid_results}

{FGVQA tested the readout where the native margin already separates the classes well; NearID tests it where that separation is weakest, macro AUROC $0.7556$ and $0.7242$, the two lowest of the seven model configurations we evaluate on the two benchmarks. NearID's own protocol asks for an integer score in $[0,10]$; we instead prompt for a binary same/different verdict and read $s(x)$ from it, since quantised scores tie too often to rank (App.~\ref{app:rubric}).} Table~\ref{tab:nearid} reports results for both Qwen3-VL models.

The uncalibrated projection substantially improves macro AUROC over the native margin, from 0.7556 to 0.8035 for Qwen3-VL-4B and from 0.7242 to 0.7796 for Qwen3-VL-8B. Reference-based calibration preserves these ranking gains, further increasing macro AUROC to 0.8049 and 0.7803, respectively. More importantly, it provides a transferable threshold, with balanced accuracies of 74.51\% and 69.67\%, respectively.

\ourmethod also improves both of NearID's benchmark-specific pairwise metrics. For Qwen3-VL-4B, SSR increases from 56.14\% to 72.00\% and PA from 67.20\% to 81.20\%. For Qwen3-VL-8B, SSR increases from 54.14\% to 67.00\% and PA from 64.74\% to 76.09\%. Since these metrics are invariant to additive shifts of the scores (App.~\ref{app:metrics}), the improvements reflect better pairwise discrimination rather than threshold adjustment alone.

The original score-based results are included for reference. Our reproduction is close to the published result \cite{cvejic2026nearid} for Qwen3-VL-8B but falls short for Qwen3-VL-4B. {The reproduction isolates how much of the gap to the rubric row is protocol: within our own harness, moving from the rubric to the continuous margin raises SSR from $7.15$ to $56.14$ and from $33.62$ to $54.14$, and PA from $18.56$ to $67.20$ and from $46.75$ to $64.74$, because quantised scores tie. \ourmethod's gain should therefore be read against the native-margin baseline, which shares its prompt and protocol.} Appendix~\ref{app:rubric} analyzes this discrepancy, attributing much of it to saturation of the 4B model's emitted scores.

{Finally, \ourmethod's balanced accuracies of 74.51\% and 69.67\% exceed what the native margin reaches when its own threshold is fitted directly on NearID labels (70.39\% and 66.70\%; Tab.~\ref{tab:nearid_full}): the calibrated readout wins even against an oracle-thresholded baseline.}

\begin{table}[t]
\centering
\setlength{\tabcolsep}{5pt}
\renewcommand{\arraystretch}{1.15}
\setlength{\aboverulesep}{0pt} 
\setlength{\belowrulesep}{0pt}
\caption{\textbf{Results on NearID}, macro-averaged over seven distractor sources. $\dag$: published results using the original 0--10 scoring rubric. All other rows are our binary evaluations. Native margin uses $s(x)$; Projection uses the uncalibrated score $p_{l^*}$; \ourmethod applies reference-based calibration. --: not applicable. Best result per model block in \textbf{bold}.}
\label{tab:nearid}
\resizebox{\columnwidth}{!}{%
\begin{tabular}{llrrrr}
\toprule
Model & Method & mAUROC $\uparrow$ & SSR\,(\%) $\uparrow$ & PA\,(\%) $\uparrow$ & Bal.\,Acc.\,(\%) $\uparrow$ \\
\midrule
\cellcolor{tabPurple}
 & Score rubric$^{\dag}$~\cite{cvejic2026nearid} & --     & 13.40 & 32.90 & --    \\
\cellcolor{tabPurple} & Native margin ($s$)                           & 0.7556 & 56.14 & 67.20 & 53.16 \\
\cellcolor{tabPurple} & Projection ($p_{l^{*}}$)                 & 0.8035 & \textbf{72.11} & 81.14 & --    \\
\cellcolor{tabPurple}\multirow{-4}{*}{Qwen3-VL-4B} & \textbf{+ \ourmethod}                               & \textbf{0.8049} & 72.00 & \textbf{81.20} & \textbf{74.51} \\
\midrule
\cellcolor{tabYellow}
 & Score rubric$^{\dag}$~\cite{cvejic2026nearid} & --     & 27.50 & 46.90 & --    \\
\cellcolor{tabYellow} & Native margin ($s$)                           & 0.7242 & 54.14 & 64.74 & 62.72 \\
\cellcolor{tabYellow} & Projection ($p_{l^{*}}$)                 & 0.7796 & 66.89 & 76.03 & --    \\
\cellcolor{tabYellow}\multirow{-4}{*}{Qwen3-VL-8B} & \textbf{+ \ourmethod}                               & \textbf{0.7803} & \textbf{67.00} & \textbf{76.09} & \textbf{69.67} \\
\bottomrule
\end{tabular}}
\end{table}
 
\subsection{The direction matters for calibrated transfer}
\label{sec:readout_analysis}

\noindent\textbf{Does calibration alone explain the gains?}
The discriminative direction, not the calibration alone, drives the accuracy gains. We apply the same reference-based calibration to margins derived from the model's own logits. {Let $s_l(x)$ be the logit-lens margin at layer $l$: the margin of Eq.~\eqref{eq:margin} computed from $W_{\mathrm{lm}}\,\mathrm{LN}(h_l(x))$.} At the layer selected by our gate, the calibrated margin reaches only 74.40\% for Qwen2.5-VL-3B and 68.47\% for InternVL3.5-1B, against 80.18\% and 79.15\% for \ourmethod (Tab.~\ref{tab:margin_ablation}). Selecting the margin's best layer on $\mathcal{D}^{A}_{\mathrm{ev}}$ raises it to 77.20\% and 70.97\%, still below \ourmethod. The gap persists at comparable ranking. On Qwen2.5-VL-3B, the best-layer margin and our projection reach AUROC 0.9241 and 0.9274, yet differ by 3.0 points in accuracy. The direction thus yields scores that transfer better once calibrated, beyond ranking.
 
\begin{table}[t]
\centering
\setlength{\tabcolsep}{5pt}
\renewcommand{\arraystretch}{1.15}
\setlength{\aboverulesep}{0pt}
\setlength{\belowrulesep}{0pt}
\caption{\textbf{Ablation of discriminative scores on FGVQA.}
We compare the native margin, intermediate-layer margins, a trained linear probe and the proposed projection under reference-based calibration. Layer choices are indicated in the row labels. Best result per model block in \textbf{bold}.}
\label{tab:margin_ablation}
\resizebox{\columnwidth}{!}{%
\begin{tabular}{llrr}
\toprule
Model & Score & mAUROC $\uparrow$ & Acc.\,(\%) $\uparrow$ \\
\midrule
\cellcolor{tabBlue}
 & Native margin $s(x)$ & \textbf{0.9357} & 73.70 \\
\cellcolor{tabBlue} & Calibrated margin $s_{l^*}(x)$ ($l^*=27$) & 0.9127 & 74.40 \\
\cellcolor{tabBlue} & Calibrated margin $s_{l_{\mathrm{best}}}(x)$ ($l_{\mathrm{best}}=35$) & 0.9241 & 77.20 \\
\cellcolor{tabBlue} & Calibrated linear probe ($l^*=27$) & 0.8131 & 75.22 \\
\cellcolor{tabBlue}\multirow{-5}{*}{Qwen2.5-VL-3B} & \textbf{\ourmethod: projection} $p_{l^*}(x)$ ($l^*=27$) & 0.9274 & \textbf{80.18} \\
\midrule
\cellcolor{tabGreen}
 & Native margin $s(x)$ & \textbf{0.8909} & 67.22 \\
\cellcolor{tabGreen} & Calibrated margin $s_{l^*}(x)$ ($l^*=18$) & 0.7804 & 68.47 \\
\cellcolor{tabGreen} & Calibrated margin $s_{l_{\mathrm{best}}}(x)$ ($l_{\mathrm{best}}=27$) & 0.8450 & 70.97 \\
\cellcolor{tabGreen} & Calibrated linear probe ($l^*=18$) & 0.8012 & 66.68 \\
\cellcolor{tabGreen}\multirow{-5}{*}{InternVL3.5-1B} & \textbf{\ourmethod: projection} $p_{l^*}(x)$ ($l^*=18$) & 0.8889 & \textbf{79.15} \\
\bottomrule
\end{tabular}}
\end{table}

\noindent\textbf{Comparison with a trained linear probe.}
We replace the contrastive direction with a logistic regression probe trained on the same labeled source pool, while retaining the reference construction and calibration procedure. Although the probe achieves higher AUROC on the source selection pool, improving it by 0.091 for Qwen2.5-VL-3B and 0.130 for InternVL3.5-1B, its benchmark accuracy is substantially lower than \ourmethod's: 75.22\% and 66.68\%, respectively. 
These results show that improving discrimination on the source data does not necessarily translate into better transfer. The contrastive direction, despite its simpler construction, provides a more effective score for cross-source evaluation. App.~\ref{app:probe} further analyzes the probe, including its angle to the contrastive direction.

\begin{figure}[t]
\centering
\includegraphics[width=\columnwidth]{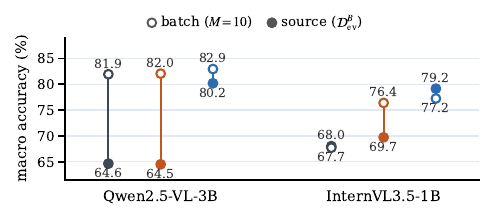}
\caption{\textbf{Where the threshold comes from.} FGVQA raw accuracy, macro-averaged
over the six sources, for \textcolor{scoreS}{$s$}, \textcolor{scoreP}{$p_{l^*}$} and
\textcolor{scoreF}{$\mathrm{frac}$} under a threshold estimated from $10$ unlabeled test
items (hollow) and one fitted on $\mathcal{D}^{B}_{\mathrm{ev}}$ (filled).}
\label{fig:thresh}
\end{figure}

\noindent\textbf{Where the threshold comes from.}
A threshold can be estimated on target data at test time or fitted on source data (\cref{fig:thresh}).
For the former (hollow), Batch Calibration (BC)~\cite{zhou2024batch} sets it to the
mean score of $10$ unlabeled test items. Here $\mathrm{frac}$ leads on both models, with $82.9\%$ against $81.9\%$ for $s$ and $82.0\%$ for $p_{l^*}$ on Qwen2.5-VL-3B, and $77.2\%$
against $67.7\%$ and $76.4\%$ on InternVL3.5-1B. Fitting the threshold on $\mathcal{D}^{B}_{\mathrm{ev}}$
exactly as $\lambda$ (filled) uses no target data, and this is where the scores separate. With $s$ and $p_{l^*}$, accuracy drops to $64.6\%$ and $64.5\%$ on Qwen2.5-VL-3B, below the $73.7\%$ that $s$ reaches with the
default zero threshold, and to $68.0\%$ and $69.7\%$ on InternVL3.5-1B. In contrast,
$\mathrm{frac}$ keeps $80.2\%$ and $79.2\%$, on par with BC. The drop stems from domain shift rather than a poor fit:
the fitted threshold helps on the source that matches the fitting data and not consistently beyond it (App.~\ref{app:srcthresh}). The references thus let a source-fitted threshold transfer.\\
\vspace{-0.5cm}

%% file: sec/5_conclusion.tex
\section{Conclusion} \label{sec:conclusion}

We revisited the reported weakness of MLLMs in same-object recognition and decomposed it into two abilities, \textit{separability} and \textit{thresholding}. Our preliminary analysis showed that base MLLMs already rank same- and different-object pairs well, and that most of the gain from pairwise fine-tuning lies in thresholding. Building on this, we proposed \ourmethod, a two-stage training-free readout that projects the residual stream onto a discriminative direction and calibrates each score against query-conditioned references. Without parameter updates or target labels, \ourmethod improves the native answer of four MLLMs on FGVQA and NearID, lifts InternVL3.5-1B above its fine-tuned counterpart, and still improves fine-tuned models. These results suggest that how an MLLM's decision is read out deserves as much attention as what it perceives. 

\noindent\textbf{Limitations and future work.} 
\ourmethod relies on a small labeled source set, and our evaluation spans models from $1$B to $8$B parameters on two benchmarks, leaving open whether the same readout geometry holds at substantially larger scale. Future work could relax this requirement and extend the readout beyond binary pairwise comparison.

%% file: sec/llm_usage.tex
\section*{LLM Usage Statement} %
We used OpenAI (ChatGPT/GPT) and Anthropic (Claude) for reviewer-style feedback on the manuscript and assistance with editing and refining content created by the authors. AI assistance covered writing, experiments, dataset preparation and annotation, while the authors led all research ideation, methodological design, core implementation, and produced all figures via programmatic rendering and Microsoft PowerPoint. The authors thoroughly reviewed and verified all outputs, and take full responsibility for all submitted content.

%% file: sec/X_suppl.tex
\appendix

\setcounter{topnumber}{3}
\setcounter{bottomnumber}{2}
\setcounter{totalnumber}{4}
\renewcommand{\topfraction}{0.92}
\renewcommand{\bottomfraction}{0.75}
\renewcommand{\textfraction}{0.06}
\renewcommand{\floatpagefraction}{0.70}

\noindent App.~\ref{app:protocol} gives the evaluation protocol: the native margin, the prompts, the reproduction of published numbers, and the metric definitions. App.~\ref{app:stage1} analyzes Stage~1, the discriminative readout: layer selection, its sensitivity, and the choice of direction. App.~\ref{app:stage2} analyzes Stage~2, the reference-based calibration: the references, the threshold, and what each component contributes. App.~\ref{app:cost} measures what the reference passes cost, App.~\ref{app:sampleeff} how much labeled data the two labeled fitting steps need and App.~\ref{app:cot} what happens when the readout is moved after a reasoning trace. 


\noindent Each claim of the main paper is supported as follows.
\begin{itemize}
\setlength{\itemsep}{1pt}\setlength{\parskip}{0pt}\setlength{\leftmargini}{1.2em}
  \item \emph{The baseline reproductions and prompt-effect diagnostics.} App.~\ref{app:reproduction} (FGVQA)
        and Apps.~\ref{app:rubric} and~\ref{app:nearid_full} (NearID).
  \item \emph{$s(x)$ is the model's own answer, not a proxy for it.} App.~\ref{app:margin_def}.
  \item \emph{Layer selection is label-free and does not depend on a tuned gate.}
        App.~\ref{app:layer}--\ref{app:layer_selection} compare the two rules;
        App.~\ref{app:gate_sensitivity} sweeps $\tau$ exhaustively.
  \item \emph{Shallow, high-AUROC layers are a shortcut, not a readout.}
        App.~\ref{app:gate_sensitivity}, which separates gated from sub-gate layers on both benchmarks.
  \item \emph{The direction has to be estimated, and estimating it by a trained probe is worse.}
        Apps.~\ref{app:margin} and~\ref{app:probe}.
  \item \emph{$\mathrm{frac}$ removes an affine distortion of the score.} App.~\ref{app:affine}.
  \item \emph{The two references are not tuned choices.} App.~\ref{app:psame} (same-object),
        App.~\ref{app:kdiff} (different-object, and $k$), App.~\ref{app:anchor} (different-object reference source).
  \item \emph{One threshold transfers across all six sources, at a measurable cost.}
        App.~\ref{app:threshold}.
  \item \emph{A constant fitted on the source pool replaces the references only where that
        pool matches the target.} App.~\ref{app:srcthresh}, behind Fig.~\ref{fig:thresh}: it
        fails on FGVQA and suffices on the Qwen3-VL NearID runs, though not where
        per-instance offsets are large (App.~\ref{app:ivlnearid}).
  \item \emph{The estimated direction, not the calibration, carries the gain.} App.~\ref{app:margin}.
  \item \emph{The NearID SSR and PA gains are not an additive recalibration.} App.~\ref{app:metrics}.
  \item \emph{No benchmark test item is excluded anywhere in the paper.} App.~\ref{app:noexclusion}.
  \item \emph{The results do not depend on the order a benchmark lists a pair in.}
        App.~\ref{app:order}.
  \item \emph{The cost of the reference passes is measured, and amortizes under reuse.}
        App.~\ref{app:cost}.
  \item \emph{The per-source losses do not track the task wording.}
        App.~\ref{app:taskword}.
  \item \emph{Both labeled fitting steps need only a few hundred labeled pairs.}
        App.~\ref{app:sampleeff}.
  \item \emph{The readout survives a reasoning trace, but is weaker read after one.}
        App.~\ref{app:cot}.
  \item \emph{The NearID results are not specific to one vision tower or training recipe.}
        App.~\ref{app:ivlnearid}.
\end{itemize}

\section{Protocol, Benchmarks and Metrics}
\label{app:protocol}

\subsection{The Native Margin}
\label{app:margin_def}

The baseline score $s(x)$ is the model's own yes/no margin at the answer position:
\begin{equation}
s(x)=
\log\!\!\sum_{v\in\mathcal{A}_{\mathrm{YES}}}\!\! e^{\ell_v(x)}
\;-\;
\log\!\!\sum_{v\in\mathcal{A}_{\mathrm{NO}}}\!\! e^{\ell_v(x)},
\label{eq:margin}
\end{equation}
where $\ell(x)$ are the output logits and $\mathcal{A}_{\mathrm{YES}},\mathcal{A}_{\mathrm{NO}}$
are the answer-token id sets. We construct these sets separately for each tokenizer by encoding the three casing variants without a leading space or special tokens: \texttt{yes}, \texttt{Yes},
\texttt{YES} for $\mathcal{A}_{\mathrm{YES}}$ and \texttt{no}, \texttt{No}, \texttt{NO} for
$\mathcal{A}_{\mathrm{NO}}$. We retain the first token ID from each encoding and remove duplicates. The two must stay disjoint; otherwise, a shared token ID would contribute to both sums and distort the margin. 
The model predicts \textsc{yes} when $s(x)>0$ and \textsc{no} otherwise.
This is the logit-space form of Eq.~\eqref{eq:native}. The two agree in sign, so they give
the same decision and the same accuracy at a zero threshold. However, they need not produce the same ranking, since
the softmax normalizer varies across items and affects the difference between the two probability masses. We therefore compute every AUROC reported for the native margin using Eq.~\eqref{eq:margin}.

\paragraph{The margin is the model's own answer, not a proxy for it.}
We compared $\mathrm{sign}(s)$ against the arg max over the \emph{full} vocabulary at the answer
position. The two agree on all $30{,}000$ FGVQA evaluations ($6{,}000$ pairs across five
configurations) and all $50{,}876$ NearID evaluations ($25{,}438$ pairs across two models), with
mean answer-token mass above $0.999$. On NearID the arg max is additionally cross-checked against
greedy decoding. The agreement is a property of the answer-first prompt rather than of the models:
under the reasoning-first prompt of App.~\ref{app:reproduction}, where the verdict follows the
reasoning, the generated answer and $\mathrm{sign}(s)$ diverge on up to $5.65\%$ of records.

\paragraph{Why AUROC is taken on the continuous margin.}
The emitted token gives only a binary decision. Binarizing the verdict would make AUROC equal to
accuracy on FGVQA's balanced sources. For Qwen2.5-VL-3B, this gives an AUROC of $0.7370$ compared with $0.9357$ for the continuous margin. We therefore use the continuous margin to evaluate the native baseline's ranking ability.

\subsection{Reproduction of Published FGVQA Numbers}
\label{app:reproduction}

Table~\ref{tab:fgvqa_repro} separates two effects that Tab.~\ref{tab:fgvqa_main} combines:
whether our harness reproduces the published baselines, and how much the answer-first prompt
changes them. All rows report raw accuracy with no readout, no
reference calibration, and no fitted threshold. The reasoning-first rows are scored on
the generated answer; the answer-first rows on the native margin, which under that prompt
is the same decision (App.~\ref{app:margin_def}). The reasoning-first rows use the
\texttt{lmms-eval} FGVQA task prompt verbatim, which is the evaluation protocol followed by
both prior papers~\cite{marsili2026same,guo2026localagent}; the answer-first rows use the prompt of Sec.~\ref{sec:preliminary:problem} and are
numerically identical to the native-margin rows of Tab.~\ref{tab:fgvqa_main}.

\begin{table*}[!htbp]
\centering
\setlength{\tabcolsep}{9.75pt}
\renewcommand{\arraystretch}{0.95}
\caption{\textbf{Reproduction of published FGVQA accuracy (\%).} Raw accuracy under the reasoning-first and answer-first prompts. $\overline{|\Delta|}$ is the mean absolute per-source deviation from the corresponding published row. $^{\dag}$: values transcribed from the cited paper's Table~1.}
\label{tab:fgvqa_repro}
\footnotesize
\begin{tabular}{llrrrrrrrr}
\toprule
& & \multicolumn{6}{c}{Accuracy (\%) by source} & & \\
\cmidrule(lr){3-8}
Model & Protocol & CUB & ILIAS & Landm. & MET & INQ. & TWIN & \textsc{Mean} & $\overline{|\Delta|}$ \\
\midrule
\multirow{3}{*}{Qwen2.5-VL-3B}
 & Reported$^{\dag}$~\cite{marsili2026same} & 84.0 & 54.5 & 79.5 & 81.6 & 74.4 & 70.4 & 74.07 & -- \\
 & Reasoning-first prompt                   & 84.57 & 54.60 & 78.80 & 78.36 & 70.90 & 68.37 & 72.60 & 1.69 \\
 & Answer-first prompt                      & 87.90 & 53.20 & 75.30 & 85.30 & 66.50 & 74.00 & 73.70 & 4.10 \\
\midrule
\multirow{3}{*}{\;\;+ TWIN (FT)}
 & Reported$^{\dag}$~\cite{marsili2026same} & 92.5 & 79.9 & 80.8 & 85.4 & 92.7 & 88.9 & 86.70 & -- \\
 & Reasoning-first prompt                   & 94.20 & 80.76 & 81.90 & 86.60 & 92.40 & 87.50 & 87.23 & 1.09 \\
 & Answer-first prompt                      & 93.50 & 82.20 & 79.40 & 86.50 & 92.70 & 87.70 & 87.00 & 1.17 \\
\midrule
\multirow{3}{*}{InternVL3.5-1B}
 & Reported$^{\dag}$~\cite{marsili2026same} & 56.1 & 60.0 & 54.1 & 73.9 & 80.4 & 67.2 & 65.28 & -- \\
 & Reasoning-first prompt                   & 58.10 & 55.50 & 56.70 & 76.58 & 77.40 & 67.10 & 65.23 & 2.48 \\
 & Answer-first prompt                      & 72.90 & 53.20 & 55.90 & 70.40 & 84.40 & 66.50 & 67.22 & 5.60 \\
\midrule
\multirow{3}{*}{\;\;+ TWIN (FT)}
 & Reported$^{\dag}$~\cite{marsili2026same} & 62.6 & 73.2 & 57.2 & 77.6 & 76.0 & 73.0 & 69.93 & -- \\
 & Reasoning-first prompt                   & 59.60 & 64.70 & 57.30 & 76.28 & 79.60 & 74.67 & 68.69 & 3.03 \\
 & Answer-first prompt                      & 72.80 & 56.60 & 58.60 & 74.40 & 84.50 & 72.30 & 69.87 & 6.77 \\
\midrule
\multirow{3}{*}{Qwen3-VL-4B}
 & Reported$^{\dag}$~\cite{guo2026localagent} & 89.6 & 89.2 & 50.9 & 54.0 & 87.9 & 89.1 & 76.78 & -- \\
 & Reasoning-first prompt                   & 83.48 & 86.60 & 83.78 & 77.23 & 91.19 & 88.29 & 85.10 & 11.49 \\
 & Answer-first prompt                      & 90.90 & 81.10 & 87.60 & 78.80 & 94.80 & 87.10 & 86.72 & 13.30 \\
\bottomrule
\end{tabular}
\end{table*}

The four model configurations from~\cite{marsili2026same} reproduce under their own protocol. Macro accuracy is within 1.5
points of the published value in all four cases, and the per-source mean absolute deviation
lies between 1.09 and 3.03 points. The two fine-tuned checkpoints were post-trained against this exact
prompt string, and~\cite{marsili2026same} evaluated all four under it, so it is the appropriate protocol for the comparison.

The answer-first prompt roughly doubles the per-source deviation, from 1.09--3.03 to 1.17--6.77
points, while leaving macro accuracy within 2 points of the published value in all four cases.
The prompt therefore redistributes accuracy across sources rather than shifting the mean: for
InternVL3.5-1B, CUB rises from 58.10 to 72.90 while MET falls from 76.58 to 70.40. Relative to
the reasoning-first prompt, the answer-first prompt raises macro accuracy for four of the five
checkpoints, by 1.10 to 1.99 points, and lowers it for one by 0.23 points. Because it does not
weaken the baseline it is compared against, holding it fixed throughout is the conservative
choice for Tab.~\ref{tab:fgvqa_main}: the gains reported there cannot be attributed to the
prompt.

Qwen3-VL-4B is the exception. Four of its six sources reproduce to a mean absolute deviation of
3.21 points, but Landmarks and MET do not: we obtain 83.78 and 77.23 against the reported 50.9
and 54.0, both of which are within four points of chance on these balanced splits. We verified
that this is not an artifact of generation truncation or answer parsing, since these are the two
shortest-generation sources in our run and yield unparseable outputs on 0.1\% and 0.3\% of
pairs, and not a checkpoint mismatch. We report the discrepancy as unexplained and draw the
comparison in Tab.~\ref{tab:fgvqa_main} against the LocalAgent and CoT-RFT rows, which are
unaffected.

\subsection{Prompt Schema}
\label{app:prompt}
 
The NearID margin baseline depends on the prompt schema. Table~\ref{tab:prompt_schema} evaluates three variants that differ in the position of the verdict: answer-only, cues followed by the answer, and answer followed by cues. The answer-first schema places the verdict at the final prompt-token position before any generated text, which is the position used by our discriminative readout.
 
\begin{table}[!htbp]
\centering
\setlength{\tabcolsep}{5pt}
\renewcommand{\arraystretch}{1.05}
\caption{NearID results under the three prompt schemas, macro-averaged over seven distractor sources.}
\label{tab:prompt_schema}
\resizebox{\columnwidth}{!}{%
\begin{tabular}{llrrrr}
\toprule
Model & Prompt schema & mAUROC & SSR\,(\%) & PA\,(\%) & Bal.\,Acc.\,(\%) \\
\midrule
\multirow{3}{*}{Qwen3-VL-4B}
 & Answer only          & 0.7549 & 55.89 & 67.06 & 54.38 \\
 & Cues $\to$ answer    & 0.7682 & 63.04 & 74.39 & 67.55 \\
 & Answer $\to$ cues    & 0.7556 & 56.14 & 67.20 & 53.16 \\
\midrule
\multirow{3}{*}{Qwen3-VL-8B}
 & Answer only          & 0.7124 & 48.06 & 59.61 & 62.50 \\
 & Cues $\to$ answer    & 0.7276 & 49.37 & 63.06 & 61.14 \\
 & Answer $\to$ cues    & 0.7242 & 54.14 & 64.74 & 62.72 \\
\bottomrule
\end{tabular}}
\end{table}
 
The preferred schema differs by model scale. For Qwen3-VL-4B, cues-before-answer yields the strongest SSR, whereas answer-first performs similarly to answer-only. For Qwen3-VL-8B, answer-first gives the strongest SSR and PA. We use answer-first for both models because it places the verdict at the final prompt-token position required by \ourmethod. 


\noindent\textbf{NearID prompts.} NearID supplies no per-source question, so the same
prompt is used for every pair. The three schemas share a byte-identical preamble and differ
only in the block that follows \texttt{OUTPUT:}. The two reasoning schemas additionally share
the \emph{same} JSON object, the same five fields and the same rules, and differ only in
whether \texttt{answer} is the first field or the last, plus the one rule line that states it.
Holding the output format fixed is what lets Tab.~\ref{tab:prompt_schema} attribute the gap
between them to the position of the verdict rather than to the cost of emitting structure. The
shared preamble is
\begin{quote}\scriptsize\ttfamily\raggedright
You are a rigorous visual evaluator for INSTANCE identity (same physical object), not category.\\
You will see TWO images:\\
- Image A\\
- Image B\\
TASK:\\
Decide whether A and B show the SAME physical object instance (e.g., the same specific car), ignoring background changes and typical viewpoint/lighting changes.\\
IMPORTANT:\\
- Do NOT use background, scene, or watermark cues as evidence.\\
- Do NOT decide based on category-level similarity (e.g., "both are sedans", "both are red").\\
- Use only object-instance cues visible on the subject itself.\\
EVIDENCE PRIORITY (use these, in order):\\
(1) Unique markings: scratches, dents, decals, stains, wear patterns, rust, custom mods\\
(2) Fine geometry/parts: headlight shapes, grille pattern, rim design, handle shape, seams\\
(3) Text/logos/serial-like details if clearly readable\\
(4) Color/paint only if it includes unique patterns (not plain "red/blue")\\
HANDLE DIFFICULT CASES:\\
- If differences can plausibly be viewpoint/lighting artifacts, do NOT over-penalize.\\
OUTPUT:
\end{quote}
\noindent and the three continuations are, for \emph{answer only},
\begin{quote}\scriptsize\ttfamily\raggedright
Answer with exactly one word, either Yes or No, and nothing else.\\
Yes = same physical instance. No = different physical instances.
\end{quote}
\noindent for \emph{cues $\to$ answer}, a JSON object whose \emph{last} field is the verdict:
\begin{quote}\scriptsize\ttfamily\raggedright
Return JSON ONLY, exactly matching this schema:\\
\{"match\_cues": ["...","..."], "conflict\_cues": ["...","..."], "background\_used": false, "confidence": "high" | "medium" | "low", "answer": "Yes" | "No"\}\\
Rules:\\
- answer must be exactly "Yes" or "No". Yes = same physical instance. No = different physical instances.\\
- match\_cues/conflict\_cues must refer to the OBJECT, not the background.\\
- background\_used must be false unless you truly cannot avoid it; if true, set confidence="low".\\
- Do not wrap the JSON in markdown fences.\\
- Do not output any text before or after the JSON object.\\
- Concise wording for both match\_cues and conflict\_cues
\end{quote}
\noindent and for \emph{answer $\to$ cues}, the schema we use, the \emph{same} JSON object with
the verdict moved to the first field:
\begin{quote}\scriptsize\ttfamily\raggedright
Return JSON ONLY, exactly matching this schema:\\
\{"answer": "Yes" | "No", "match\_cues": ["...","..."], "conflict\_cues": ["...","..."], "background\_used": false, "confidence": "high" | "medium" | "low"\}\\
Rules:\\
- answer must be exactly "Yes" or "No". Yes = same physical instance. No = different physical instances.\\
- answer comes FIRST, before the cues; then justify it with match\_cues and conflict\_cues.\\
- match\_cues/conflict\_cues must refer to the OBJECT, not the background.\\
- background\_used must be false unless you truly cannot avoid it; if true, set confidence="low".\\
- Do not wrap the JSON in markdown fences.\\
- Do not output any text before or after the JSON object.\\
- Concise wording for both match\_cues and conflict\_cues
\end{quote}

\noindent\textbf{FGVQA questions.} FGVQA ships a different question with each of its six
sources. We keep each question verbatim and append the fixed answer-first instruction of
Sec.~\ref{sec:preliminary:problem}, \textit{``First state your answer in \texttt{<answer>} tags as
\texttt{<answer>yes</answer>} or \texttt{<answer>no</answer>}, then explain your
reasoning''}, which is identical across all six FGVQA sources and all evaluated models. The six
questions, reproduced verbatim, are:
\begin{itemize}
\setlength{\itemsep}{1pt}\setlength{\parskip}{0pt}\setlength{\leftmargini}{1.2em}
  \item \textbf{CUB:} ``Do these two images show a bird of the same species?''
  \item \textbf{Landmarks:} ``Do these two images contain the same landmark?''
  \item \textbf{MET:} ``Do these two images contain the same piece of art?''
  \item \textbf{INQUIRE:} ``Do these two images show an animal or plant of the same
        scientific species?''
  \item \textbf{ILIAS:} ``Do these images contain the same or identical products? For two
        products to be considered identical, minor changes such as those that can be
        explained by context, backgrounds or photography conditions are allowed, but
        characteristic features of the product (color, shape, size, etc.) should remain
        consistent.''
  \item \textbf{TWIN:} ``Are these images of the same or identical products? For two
        products to be considered identical, minor changes such as those that can be
        explained context, backgrounds or photography conditions are allowed, but
        characteristic features of the product (color, shape, size, etc.) should remain
        consistent. For images with multiple products, compare only the primary product.''
\end{itemize}
Only ILIAS and TWIN carry a definition of identity, and the two differ: TWIN opens with
\emph{``Are these images of''} rather than \emph{``Do these images contain''} and adds the
instruction to compare only the primary product. 
 
\subsection{The Benchmark's 0--10 Score Rubric}
\label{app:rubric}
 
The NearID protocol asks the model to emit an integer similarity score in $[0,10]$. SSR compares the scores of a positive and a negative (distractor) pair; ties occur when both receive the same score.

The 4B model outputs 10 for 73.0\% of pairs, including 93.2\% of positive pairs and 80.6\% of distractor pairs. Consequently, 76.55\% of its terms are ties, with 99.4\% of these being 10--10 ties. The 8B model is less saturated, assigning 10, 0, and 1 to 35.1\%, 33.3\%, and 15.9\% of pairs, respectively. Its tie rate is 36.60\%, with 76.7\% of ties at 10 and 22.2\% at 0. In contrast, the binary prompt produces continuous margins, reducing the tie rates to 1.10\% and 0.91\% for the 4B and 8B models, respectively.

Our reproduction obtains PA 46.75 for the 8B model, close to the published 46.9, but only 18.56 for the 4B model, compared with the published 32.9. We report this discrepancy as a limitation of our reproduction of the original rubric. Accordingly, the main paper compares the native margin with the discriminative readout under the same binary prompt, rather than comparing the rubric results with \ourmethod.
 
\subsection{Metric Definitions and Invariance Checks}
\label{app:metrics}

We follow NearID's evaluation protocol for SSR and PA, which compares each positive pair against two negative pairs:
\begin{equation}
\begin{aligned}
&\sigma(\mathrm{img}_1,\mathrm{img}_2)
-\sigma(\mathrm{img}_1,\mathrm{nimg}_1),\\
&\sigma(\mathrm{img}_1,\mathrm{img}_2)
-\sigma(\mathrm{img}_2,\mathrm{nimg}_2).
\end{aligned}
\end{equation}
Here $\sigma$ stands for whichever pair score is being evaluated (the native margin $s$, the projection $p$, or $\mathrm{frac}$), $\mathrm{img}_1,\mathrm{img}_2$ follow NearID's pair notation, and $\mathrm{nimg}_k$ is the near-identity distractor generated for $\mathrm{img}_k$. SSR
counts a row as a success only when both comparisons are positive, whereas PA pools the
comparisons and reports the fraction that are. We use these two comparisons throughout to
remain consistent with the benchmark.

For AUROC, we assign half credit to ties between positive and negative scores, following the standard mid-rank convention. Ties are particularly common for the native margins because the output logits are quantized in bfloat16. The log-sum-exp operation further compounds this quantization, yielding an effective score grid of approximately $0.25$. Consequently, the $25{,}438$ NearID pair scores for Qwen3-VL-4B collapse onto only $198$ distinct values. Assigning zero credit to tied comparisons would penalize the native margin relative to our continuous projection scores; assigning half credit treats these comparisons neutrally.

We compute metrics separately for each distractor source and then macro-average them. Macro-averaging keeps within-source discrimination separate from cross-source calibration: pooling every source into one ranking lets a shift in score scale between sources depress AUROC even when each source is separately well ordered. Because NearID's seven sources each contribute 500 rows with the same positive/negative composition, the row-averaged metrics (SSR, PA, and balanced accuracy) coincide exactly with their pooled counterparts; AUROC is not an average of per-row quantities and does not coincide in general. We therefore report macro-averaged values throughout, for consistency across both benchmarks.

We also verify that the gains in SSR and PA cannot be explained by an additive shift of the scores. Both metrics depend on differences between pair scores and are therefore invariant to adding a constant to every score. As a control, adding $5$ to every native margin reproduces the original SSR and PA to within $10^{-6}$ for both models. Thus, the improvements in these metrics reflect changes in pairwise ordering rather than an additive recalibration. Balanced accuracy is not invariant to such shifts, since they change the effective decision threshold.

Finally, the published score-rubric rows in Tab.~\ref{tab:nearid_full} have no AUROC reported by the benchmark, and none of the score-rubric rows have a natural threshold for balanced accuracy; we omit those entries accordingly.

\subsection{Every Test Item Is Scored}
\label{app:noexclusion}

A guard excludes items with a degenerate reference interval,
$|p_{\mathrm{same}}(x)-p_{\mathrm{diff}}(x)|\leq 10^{-6}$.
However, the guard never fires across any evaluated model configuration
on either FGVQA or NearID. Across the five FGVQA configurations the
narrowest interval observed anywhere is $0.080$ (Qwen2.5-VL-3B), with
per-configuration minima ranging from $0.080$ to $5.157$ -- more than
four orders of magnitude above the threshold.

A small number of items instead have an \emph{inverted} interval,
$p_{\mathrm{same}}(x)<p_{\mathrm{diff}}(x)$. A negative denominator
reverses the direction of $\mathrm{frac}$ for that item rather than
leaving it undefined, so the guard does not catch these cases and we do
not exclude them. They are rare and confined to one model family: $9$
items ($0.15\%$) on Qwen2.5-VL-3B and $6$ ($0.10\%$) on its
TWIN-finetuned variant, and none on either InternVL3.5-1B arm or on
Qwen3-VL-4B. All test items are therefore retained, and every reported
metric is computed on the full evaluation set.

\subsection{NearID Method Ladder}
\label{app:nearid_full}

Table~\ref{tab:nearid_full} expands on Tab.~\ref{tab:nearid} by separating the effects of the estimated projection and reference calibration, alongside source-fitted threshold baselines and an oracle upper bound. Almost all of the ranking improvement comes from the projection itself, which raises macro AUROC from 0.7556 to 0.8035 on Qwen3-VL-4B and from 0.7242 to 0.7796 on Qwen3-VL-8B. Reference calibration adds only 0.0014 and 0.0007 on top, leaving ranking largely unchanged; its main role is to provide a decision threshold for the uncalibrated projection.

\begin{table}[!htbp]
\centering
\setlength{\tabcolsep}{5pt}
\renewcommand{\arraystretch}{1.05}
\caption{Full NearID method comparison, macro-averaged over seven distractor sources. $\hat\omega$ and $\hat\theta$ are source-fitted constant thresholds; the oracle thresholds use test labels and are upper-bound diagnostics. Balanced accuracy is omitted where no threshold is defined.}
\label{tab:nearid_full}
\resizebox{\columnwidth}{!}{%
\begin{tabular}{llrrrr}
\toprule
Model & Method & mAUROC & SSR\,(\%) & PA\,(\%) & Bal.\,Acc.\,(\%) \\
\midrule
\multirow{8}{*}{Qwen3-VL-4B}
 & Score rubric (published)~\cite{cvejic2026nearid} & --     & 13.40 & 32.90 & --    \\
 & Score rubric (our run)                           & 0.6314 &  7.15 & 18.56 & --    \\
 & Native margin ($s$)                              & 0.7556 & 56.14 & 67.20 & 53.16 \\
 & \quad + source-fitted $\hat\omega$                  & 0.7556 & 56.14 & 67.20 & 70.09 \\
 & \quad + oracle $\omega$                          & 0.7556 & 56.14 & 67.20 & 70.39 \\
 & Projection ($p_{l^{*}}$)                          & 0.8035 & \textbf{72.11} & 81.14 & --    \\
 & \quad + source-fitted $\hat\theta$                  & 0.8035 & \textbf{72.11} & 81.14 & 74.16 \\
 & \textbf{+ \ourmethod}                                 & \textbf{0.8049} & 72.00 & \textbf{81.20} & \textbf{74.51} \\
\midrule
\multirow{8}{*}{Qwen3-VL-8B}
 & Score rubric (published)~\cite{cvejic2026nearid} & --     & 27.50 & 46.90 & --    \\
 & Score rubric (our run)                           & 0.7066 & 33.62 & 46.75 & --    \\
 & Native margin ($s$)                              & 0.7242 & 54.14 & 64.74 & 62.72 \\
 & \quad + source-fitted $\hat\omega$                  & 0.7242 & 54.14 & 64.74 & 65.80 \\
 & \quad + oracle $\omega$                          & 0.7242 & 54.14 & 64.74 & 66.70 \\
 & Projection ($p_{l^{*}}$)                          & 0.7796 & 66.89 & 76.03 & --    \\
 & \quad + source-fitted $\hat\theta$                  & 0.7796 & 66.89 & 76.03 & \textbf{70.80} \\
 & \textbf{+ \ourmethod}                                 & \textbf{0.7803} & \textbf{67.00} & \textbf{76.09} & 69.67 \\
\bottomrule
\end{tabular}}
\end{table}

The native margin's low balanced accuracy stems mainly from threshold placement rather than weak ranking. Fitting a single constant threshold \(\hat{\omega}\) on \(\mathcal{D}^{B}_{\mathrm{ev}}\), without modifying the margin itself, lifts balanced accuracy from \(53.16\%\) to \(70.09\%\) on the 4B model and from \(62.72\%\) to \(65.80\%\) on the 8B model. An oracle threshold chosen on test labels adds only \(0.30\) and \(0.90\) points beyond this, showing that \(\hat{\omega}\) already recovers nearly all of the gain available to a fixed threshold. Because NearID's source pool is drawn from the benchmark's own training split, a scalar threshold fitted there transfers directly to the test set.

The same pattern holds for the projection score: fitting a scalar threshold \(\hat{\theta}\) on \(\mathcal{D}^{B}_{\mathrm{ev}}\) reaches \(74.16\%\) balanced accuracy on the 4B model (vs.\ \(74.51\%\) for \ourmethod{}) and \(70.80\%\) on the 8B model (vs.\ \(69.67\%\) for \ourmethod{}), a margin of \(+0.35\) and \(-1.13\) points for reference calibration. On FGVQA (Fig.~\ref{fig:thresh}), where the source pool comes from TWIN while evaluation spans six benchmark sources, the outcome reverses: under that domain shift, the same source-fitted constants fall \(15.68\) and \(9.43\) points behind \ourmethod{} (see App.~\ref{app:srcthresh} for the per-source breakdown).

Finally, rows with a fitted constant share the same AUROC, SSR, and PA as the corresponding score above them by construction, since a constant threshold changes neither the overall ranking nor the within-row score differences that define SSR and PA.

\section{Stage 1: The Discriminative Readout}
\label{app:stage1}

\subsection{Layer-Selection Rules}
\label{app:layer}
 
Although \ourmethod{} selects the readout depth with the label-free answer-token gate of Eq.~\eqref{eq:stable_layer_selection} (referred to below as the \emph{stable-layer rule}), taking the shallowest layer from which the answer-token mass remains above \(\tau\) at every deeper layer, a natural supervised alternative is to choose the layer that maximizes AUROC on the labeled selection pool \(\mathcal{D}_{\mathrm{ev}}^{A}\). To keep the comparison controlled, we restrict this alternative to the layers that pass the same mass gate (\(m_l \ge \tau\)), and refer to it as \emph{gated AUROC-argmax}. Throughout the appendix, layer indices follow each model family's indexing convention: 0-based for Qwen2.5-VL-3B ($0$--$35$) and InternVL3.5-1B ($0$--$27$), and 1-based for Qwen3-VL-4B, Qwen3-VL-8B and InternVL3.5-8B ($1$--$36$).

 
\begin{table}[!htbp]
\centering
\setlength{\tabcolsep}{5pt}
\renewcommand{\arraystretch}{1.05}
\caption{Gated AUROC-argmax versus stable-layer selection. Accuracy is balanced accuracy on NearID and raw accuracy on FGVQA (\%).}
\label{tab:layer_selection}
\resizebox{\columnwidth}{!}{%
\begin{tabular}{llrrrr}
\toprule
Benchmark & Model &
  \multicolumn{2}{c}{Argmax} &
  \multicolumn{2}{c}{Stable} \\
\cmidrule(lr){3-4}\cmidrule(lr){5-6}
 & & Layer & Acc.\,(\%) & Layer & Acc.\,(\%) \\
\midrule
NearID & Qwen3-VL-4B    & 24 & 74.51 & 24 & 74.51 \\
NearID & Qwen3-VL-8B    & 22 & 72.86 & 24 & 69.67 \\
FGVQA  & Qwen2.5-VL-3B  & 35 & 73.42 & 27 & 80.18 \\
FGVQA  & InternVL3.5-1B & 15 & 77.45 & 18 & 79.15 \\
\bottomrule
\end{tabular}}
\end{table}

\subsection{Comparing the Two Selection Rules}
\label{app:layer_selection}

Table~\ref{tab:layer_selection} compares the two rules, and their relative performance tracks whether the selection pool matches the target distribution. On NearID, \(\mathcal{D}_{\mathrm{ev}}^{A}\) is drawn from the benchmark's own training split and is therefore in-distribution: the two rules agree on Qwen3-VL-4B, while gated AUROC-argmax achieves higher balanced accuracy on Qwen3-VL-8B. On FGVQA, by contrast, \(\mathcal{D}_{\mathrm{ev}}^{A}\) is drawn from TWIN while evaluation spans all six benchmark sources under domain shift, and the stable-layer rule outperforms gated AUROC-argmax on both models. In particular, InternVL3.5-1B shows that higher source-pool AUROC does not guarantee better transfer: layer~15 leads layer~18 on \(\mathcal{D}_{\mathrm{ev}}^{A}\) (0.7800 vs.\ 0.7578, Tab.~\ref{tab:tau_fgvqa}), yet drops from \(79.15\%\) to \(77.45\%\) across FGVQA.

Overall, gated AUROC-argmax only improves on the stable-layer rule when a labeled in-distribution pool is available (NearID-8B), whereas the label-free rule transfers more reliably under domain shift.
\subsection{Sensitivity to the Gate Threshold}
\label{app:gate_sensitivity}

We fix \(\tau=0.10\) across all models and benchmarks. Because the gate
operates solely on the answer-token mass \(m_l\) from a forward pass,
\(\tau\) uses no pair labels and is never tuned on any validation or
benchmark split. The sweeps below are purely diagnostic, performed after
fixing \(\tau=0.10\) to understand how layer selection and accuracy behave
as \(\tau\) varies.

\begin{figure}[!htbp]
    \centering
    \includegraphics[width=\linewidth]{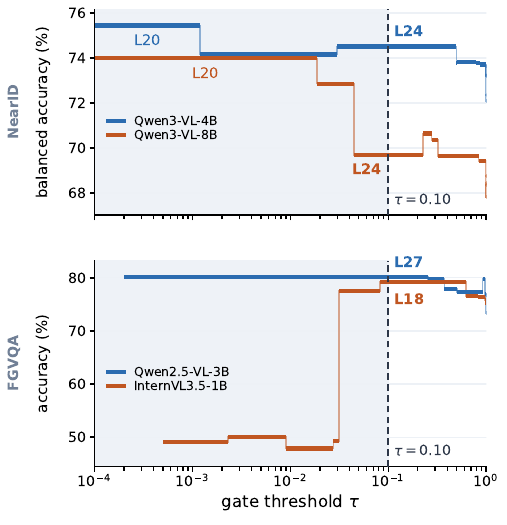}
    \caption{Final accuracy as a function of the gate threshold $\tau$ under stable-layer selection. Horizontal segments mark intervals with identical selected layer, threshold, and accuracy; the dashed line marks the fixed $\tau=0.10$.}
    \label{fig:gate_sensitivity}
\end{figure}

\paragraph{Piecewise-constant sweep and fixed-\(\tau\) trade-off.}
A layer \(l\) passes the gate whenever \(\tau \le m_l\). Consequently,
the candidate set, selected layer \(l^{*}\), fitted threshold \(\lambda\),
and downstream accuracy change only when \(\tau\) crosses a layer's
measured mass, making the mapping \(\tau \mapsto l^{*}\) piecewise
constant. Figure~\ref{fig:gate_sensitivity} plots accuracy across all
exact \(\tau\) intervals under our stable-layer rule; the full breakpoint
tables are given in Tabs.~\ref{tab:tau_nearid} (NearID) and~\ref{tab:tau_fgvqa}
(FGVQA).

Two patterns stand out. First, \(\tau=0.10\) is a fixed rule, not a
per-model optimum: it selects the best layer on both FGVQA models
(Tab.~\ref{tab:tau_fgvqa}) and lands within \(0.93\) points of the best
stable layer on NearID-4B, but costs \(4.31\) points on NearID-8B
(\(69.67\%\) at layer~24 vs.\ \(73.98\%\) at layer~20 for \(\tau \le 0.0186\);
Tab.~\ref{tab:tau_nearid}). We accept this gap rather than tuning \(\tau\)
per benchmark, which would require target labels. Second, setting \(\tau\)
too high pushes selection to the output layer, where transfer can degrade:
on Qwen2.5-VL-3B (Tab.~\ref{tab:tau_fgvqa}), \(\text{AUROC}(\text{frac})\)
is flat across mid-to-late layers but drops from \(0.9321\) at layer~34 to
\(0.8475\) at layer~35 because the raw projection itself stops transferring
(FGVQA mAUROC \(0.9359 \to 0.8828\) from layer~27 to layer~35) even while its TWIN selection-pool AUROC rises
(\(0.8178 \to 0.8242\)), which is why gated argmax overfits to layer~35
(Tab.~\ref{tab:layer_selection}) whereas the stable-layer rule does not.

\paragraph{Stability around \(\tau=0.10\).}
On NearID-4B and FGVQA-Qwen2.5-VL-3B, \(l^{*}\) is insensitive to \(\tau\),
staying fixed over wide intervals spanning more than an order of magnitude
(\((0.0299, 0.4949]\) and \((0.0188, 0.2528]\); Tabs.~\ref{tab:tau_nearid}
and~\ref{tab:tau_fgvqa}). The margin below \(0.10\) is tighter on NearID-8B
and FGVQA-InternVL3.5-1B, where \(l^{*}\) switches once \(\tau\) drops
below \(0.0447\) and \(0.0826\), respectively.

InternVL3.5-1B also illustrates why the stable-layer rule is needed
over a naive first-crossing rule. Its answer-token mass is non-monotonic
across layers 12--17: it crosses \(0.10\) transiently at layer~12 (and
layer~15, \(m_{15}=0.1442\)) before dipping back below \(0.10\) and staying
above it only from layer~18 onward. Skipping those transient crossings
yields \(79.15\%\) at layer~18, whereas lowering \(\tau\) below \(0.0826\)
admits layer~15 (\(77.45\%\)), and lowering it below \(0.0314\) collapses
accuracy to chance (\(\approx 50\%\); Tab.~\ref{tab:tau_fgvqa}).

\paragraph{Why sub-gate layers fail.}
Admitting low-mass layers (\(\tau < 0.10\)) under ungated or argmax
selection exposes two distinct failure modes:
\begin{itemize}
    \item \emph{Inverted reference intervals.} At very shallow layers, the
    model cannot yet distinguish same- from different-object references, so
    the same-object reference can score below the different-object one
    (\(p_{\mathrm{same}} < p_{\mathrm{diff}}\)). This flips the sign of
    the denominator in \(\mathrm{frac}(x)\) and reverses the calibrated
    ranking, driving AUROC below \(0.5\), for example \(0.38\)--\(0.39\)
    with near-chance accuracy at layers 9--10 on NearID-8B
    (Tab.~\ref{tab:tau_nearid}), and similarly at layers 8--11 on FGVQA
    (Tab.~\ref{tab:tau_fgvqa}).
    \item \emph{Generator-artifact shortcuts on NearID.} More subtly,
    layer~19 on NearID avoids reference inversion and even achieves higher
    aggregate accuracy than the gated layers (\(81.95\%\) vs.\ \(74.51\%\)
    on 4B; Tab.~\ref{tab:tau_nearid}). However, NearID's seven distractor
    generators differ widely in visual realism, so a genuine object-identity
    readout should vary markedly in accuracy across generators. Table~\ref{tab:tau_spread}
    shows a clean separation: every gated layer varies by \(15.8\)--\(20.7\)
    percentage points between the hardest and easiest generator (e.g.,
    \(67.6\%\) on Flux~1024 vs.\ \(85.7\%\) on PowerPaint on 8B), whereas
    every sub-gate layer varies by only \(0.5\)--\(3.4\) points (e.g.,
    \(98.1\)--\(99.5\%\) across all seven generators at 4B layer~19).
    Uniform near-ceiling accuracy across generators of very different
    difficulty indicates that these shallow layers detect a property shared
    by all negatives, that the distractor image is AI-generated, rather
    than object identity. FGVQA confirms this directly: when both images are
    real photographs, the corresponding shallow band (InternVL3.5-1B
    layers 8--11, Tab.~\ref{tab:tau_fgvqa}) drops to chance
    (\(47.9\)--\(50.1\%\)).
\end{itemize}
Note that this per-generator spread check uses test labels and is strictly
a post-hoc diagnostic; it plays no role in selecting \(\tau\) or \(l^{*}\).

\begin{table}[!htbp]
\centering
\setlength{\tabcolsep}{3.4pt}
\renewcommand{\arraystretch}{1.02}
\caption{\textbf{Gate-threshold sweep on NearID} over $\tau\in(0,1]$. Each row is an interval selecting the same layer and producing identical metrics; $\star$ marks the fixed $\tau=0.10$. Stable selection is the paper's rule, while gated argmax is included for comparison.}
\label{tab:tau_nearid}
\resizebox{\columnwidth}{!}{%
\begin{tabular}{lrrrrr}
\toprule
\textbf{Interval of $\tau$} & $l^{*}$ & $m_{l^{*}}$ & $\lambda$ & mAUROC($\mathrm{frac}$) & Bal.\,Acc.\,(\%) \\
\midrule
\multicolumn{6}{l}{\emph{Qwen3-VL-4B} --- stable} \\[1pt]
$(0,\,0.0012]$ & 20 & 0.0033 & $+0.75$ & 0.8236 & 75.44 \\
$(0.0012,\,0.0299]$ & 23 & 0.0299 & $+0.60$ & 0.8068 & 74.15 \\
$(0.0299,\,0.4949]$ & 24\,$\star$ & 0.4949 & $+0.50$ & 0.8049 & 74.51 \\
$(0.4949,\,0.5075]$ & 25 & 0.5075 & $+0.45$ & 0.7983 & 73.78 \\
$(0.5075,\,0.7938]$ & 26 & 0.9287 & $+0.50$ & 0.8022 & 73.81 \\
$(0.7938,\,0.8694]$ & 29 & 0.8694 & $+0.45$ & 0.8030 & 73.79 \\
$(0.8694,\,0.9949]$ & 30 & 0.9949 & $+0.45$ & 0.7985 & 73.71 \\
$(0.9949,\,0.9983]$ & 31 & 0.9983 & $+0.45$ & 0.7952 & 73.20 \\
$(0.9983,\,0.9989]$ & 32 & 0.9989 & $+0.50$ & 0.7959 & 73.63 \\
$(0.9989,\,0.9991]$ & 33 & 0.9993 & $+0.55$ & 0.7942 & 73.23 \\
$(0.9991,\,0.9993]$ & 35 & 0.9993 & $+0.70$ & 0.7862 & 72.34 \\
$(0.9993,\,1]$ & 36 & 1.0000 & $+0.80$ & 0.7773 & 72.08 \\
\midrule
\multicolumn{6}{l}{\emph{Qwen3-VL-4B} --- gated argmax} \\[1pt]
$(0,\,0.0048]$ & 19 & 0.0048 & $+0.95$ & 0.8942 & 81.95 \\
$(0.0048,\,0.4949]$ & 24\,$\star$ & 0.4949 & $+0.50$ & 0.8049 & 74.51 \\
$(0.4949,\,0.9287]$ & 26 & 0.9287 & $+0.50$ & 0.8022 & 73.81 \\
$(0.9287,\,0.9949]$ & 30 & 0.9949 & $+0.45$ & 0.7985 & 73.71 \\
$(0.9949,\,0.9989]$ & 32 & 0.9989 & $+0.50$ & 0.7959 & 73.63 \\
$(0.9989,\,0.9993]$ & 33 & 0.9993 & $+0.55$ & 0.7942 & 73.23 \\
$(0.9993,\,1]$ & 36 & 1.0000 & $+0.80$ & 0.7773 & 72.08 \\
\midrule
\multicolumn{6}{l}{\emph{Qwen3-VL-8B} --- stable} \\[1pt]
$(0,\,0.0186]$ & 20 & 0.0393 & $+0.70$ & 0.8121 & 73.98 \\
$(0.0186,\,0.0447]$ & 22 & 0.1224 & $+0.65$ & 0.8051 & 72.86 \\
$(0.0447,\,0.2261]$ & 24\,$\star$ & 0.2261 & $+0.45$ & 0.7803 & 69.67 \\
$(0.2261,\,0.2759]$ & 25 & 0.3591 & $+0.40$ & 0.7831 & 70.64 \\
$(0.2759,\,0.3207]$ & 29 & 0.3207 & $+0.40$ & 0.7758 & 70.35 \\
$(0.3207,\,0.8339]$ & 30 & 0.8339 & $+0.40$ & 0.7690 & 69.64 \\
$(0.8339,\,0.9918]$ & 31 & 0.9966 & $+0.40$ & 0.7629 & 69.42 \\
$(0.9918,\,0.993]$ & 33 & 0.9930 & $+0.45$ & 0.7567 & 68.75 \\
$(0.993,\,0.9986]$ & 34 & 0.9986 & $+0.50$ & 0.7496 & 68.35 \\
$(0.9986,\,0.9997]$ & 35 & 0.9997 & $+0.65$ & 0.7329 & 67.81 \\
$(0.9997,\,1]$ & 36 & 1.0000 & $+0.85$ & 0.7489 & 68.43 \\
\midrule
\multicolumn{6}{l}{\emph{Qwen3-VL-8B} --- gated argmax} \\[1pt]
$(0,\,0.0061]$ & 10 & 0.0061 & $-0.20$ & 0.3823 & 52.32 \\
$(0.0061,\,0.0093]$ & 9 & 0.0093 & $-0.20$ & 0.3891 & 52.97 \\
$(0.0093,\,0.0616]$ & 19 & 0.0616 & $+0.75$ & 0.9004 & 82.16 \\
$(0.0616,\,0.1224]$ & 22\,$\star$ & 0.1224 & $+0.65$ & 0.8051 & 72.86 \\
$(0.1224,\,0.9222]$ & 26 & 0.9222 & $+0.45$ & 0.7873 & 70.25 \\
$(0.9222,\,0.9966]$ & 31 & 0.9966 & $+0.40$ & 0.7629 & 69.42 \\
$(0.9966,\,0.9986]$ & 34 & 0.9986 & $+0.50$ & 0.7496 & 68.35 \\
$(0.9986,\,1]$ & 36 & 1.0000 & $+0.85$ & 0.7489 & 68.43 \\
\bottomrule
\end{tabular}}
\end{table}

\begin{table}[!htbp]
\centering
\setlength{\tabcolsep}{3.4pt}
\renewcommand{\arraystretch}{1.02}
\caption{\textbf{Gate-threshold sweep on FGVQA} over $\tau\in(0,1]$ under stable-layer selection. $\star$ marks the fixed $\tau=0.10$. Sel.\,AUROC$(p)$ is measured on the TWIN selection pool; mAUROC$(\mathrm{frac})$ and raw accuracy (\%) are measured on FGVQA, macro-averaged over six sources. Dashed entries were not evaluated.}
\label{tab:tau_fgvqa}
\resizebox{\columnwidth}{!}{%
\begin{tabular}{lrrrrrr}
\toprule
\textbf{Interval of $\tau$} & $l^{*}$ & $m_{l^{*}}$ & Sel.\,AUROC$(p)$ & $\lambda$ & mAUROC($\mathrm{frac}$) & Acc.\,(\%) \\
\midrule
\multicolumn{7}{l}{\emph{Qwen2.5-VL-3B}} \\[1pt]
$(0,\,0.0001]$ & 16 & 0.0002 & \textemdash & \textemdash & \textemdash & \textemdash \\
$(0.0001,\,0.0002]$ & 21 & 0.0016 & \textemdash & \textemdash & \textemdash & \textemdash \\
$(0.0002,\,0.0188]$ & 26 & 0.0188 & 0.8237 & $+0.65$ & 0.9267 & 80.13 \\
$(0.0188,\,0.2528]$ & 27\,$\star$ & 0.2528 & 0.8178 & $+0.65$ & 0.9274 & 80.18 \\
$(0.2528,\,0.3733]$ & 28 & 0.3733 & 0.8180 & $+0.65$ & 0.9282 & 79.70 \\
$(0.3733,\,0.5022]$ & 29 & 0.5022 & 0.8180 & $+0.70$ & 0.9285 & 77.85 \\
$(0.5022,\,0.9185]$ & 30 & 0.9306 & 0.8157 & $+0.70$ & 0.9281 & 77.32 \\
$(0.9185,\,0.9639]$ & 32 & 0.9639 & 0.8195 & $+0.65$ & 0.9307 & 79.82 \\
$(0.9639,\,0.9898]$ & 33 & 0.9898 & 0.8206 & $+0.70$ & 0.9308 & 76.95 \\
$(0.9898,\,0.9937]$ & 34 & 0.9937 & 0.8216 & $+0.70$ & 0.9321 & 76.82 \\
$(0.9937,\,0.9989]$ & 35 & 0.9989 & 0.8242 & $+0.50$ & 0.8475 & 73.42 \\
$(0.9989,\,1]$ & \textemdash & \textemdash & \multicolumn{4}{c}{\emph{gate empty}} \\
\midrule
\multicolumn{7}{l}{\emph{InternVL3.5-1B}} \\[1pt]
$(0,\,0.0005]$ & 7 & 0.0005 & \textemdash & \textemdash & \textemdash & \textemdash \\
$(0.0005,\,0.0023]$ & 8 & 0.0023 & 0.5751 & $+0.85$ & 0.4801 & 49.08 \\
$(0.0023,\,0.009]$ & 9 & 0.0090 & 0.5826 & $+0.65$ & 0.4819 & 50.10 \\
$(0.009,\,0.0275]$ & 10 & 0.0275 & 0.5849 & $+1.25$ & 0.4935 & 47.88 \\
$(0.0275,\,0.0314]$ & 11 & 0.0383 & 0.5827 & $+0.95$ & 0.5029 & 49.28 \\
$(0.0314,\,0.0826]$ & 15 & 0.1442 & 0.7800 & $+0.20$ & 0.8656 & 77.45 \\
$(0.0826,\,0.6217]$ & 18\,$\star$ & 0.6217 & 0.7578 & $+0.25$ & 0.8889 & 79.15 \\
$(0.6217,\,0.8139]$ & 19 & 0.8139 & 0.7419 & $+0.30$ & 0.8824 & 76.50 \\
$(0.8139,\,0.9678]$ & 20 & 0.9678 & 0.7404 & $+0.40$ & 0.8839 & 76.33 \\
$(0.9678,\,0.9784]$ & 21 & 0.9997 & 0.7313 & $+0.45$ & 0.8809 & 75.73 \\
$(0.9784,\,0.9997]$ & 25 & 0.9998 & 0.7327 & $+0.40$ & 0.8880 & 75.18 \\
$(0.9997,\,1]$ & \textemdash & \textemdash & \multicolumn{4}{c}{\emph{gate empty}} \\
\bottomrule
\end{tabular}}
\end{table}

\begin{table}[!htbp]
\centering
\setlength{\tabcolsep}{4.2pt}
\renewcommand{\arraystretch}{1.02}
\caption{\textbf{Per-source pairwise accuracy (PA) for gated and sub-gate layers.} Range and spread of calibrated PA across seven NearID generators, alongside PA for the raw projection.}
\label{tab:tau_spread}
\resizebox{\columnwidth}{!}{%
\begin{tabular}{lllrrrr}
\toprule
Model & $l$ & Region & PA min & PA max & Spread & PA$(p)$ \\
\midrule
Qwen3-VL-4B & 19 & \textbf{sub-gate} & 98.10 & 99.50 & \textbf{1.40} & 99.23 \\
Qwen3-VL-4B & 24 & gated & 73.00 & 91.60 & \textbf{18.60} & 81.14 \\
Qwen3-VL-4B & 26 & gated & 72.40 & 91.50 & \textbf{19.10} & 81.04 \\
Qwen3-VL-4B & 30 & gated & 70.80 & 91.00 & \textbf{20.20} & 79.89 \\
Qwen3-VL-4B & 32 & gated & 69.70 & 90.40 & \textbf{20.70} & 79.10 \\
Qwen3-VL-4B & 33 & gated & 70.20 & 90.20 & \textbf{20.00} & 79.26 \\
Qwen3-VL-4B & 36 & gated & 68.70 & 88.00 & \textbf{19.30} & 77.39 \\
Qwen3-VL-8B & 9 & \textbf{sub-gate} & 43.90 & 44.40 & \textbf{0.50} & 99.39 \\
Qwen3-VL-8B & 10 & \textbf{sub-gate} & 39.30 & 40.10 & \textbf{0.80} & 99.57 \\
Qwen3-VL-8B & 19 & \textbf{sub-gate} & 94.50 & 97.90 & \textbf{3.40} & 96.40 \\
Qwen3-VL-8B & 22 & gated & 72.40 & 89.50 & \textbf{17.10} & 79.96 \\
Qwen3-VL-8B & 24 & gated & 67.60 & 85.70 & \textbf{18.10} & 76.03 \\
Qwen3-VL-8B & 26 & gated & 70.90 & 86.70 & \textbf{15.80} & 78.80 \\
Qwen3-VL-8B & 31 & gated & 64.60 & 83.60 & \textbf{19.00} & 73.07 \\
Qwen3-VL-8B & 34 & gated & 61.80 & 82.40 & \textbf{20.60} & 71.50 \\
Qwen3-VL-8B & 36 & gated & 66.00 & 84.30 & \textbf{18.30} & 73.79 \\
\bottomrule
\end{tabular}}
\end{table}

\subsection{Discriminative Direction versus a Trained Probe}
\label{app:probe}

We compare the difference-of-means direction with a logistic probe trained
on the same source pool \(\mathcal{D}_{\mathrm{tr}}\), at the layer
selected by our label-free mass gate (\(l^{*}{=}27\) for Qwen2.5-VL-3B and
\(l^{*}{=}18\) for InternVL3.5-1B). The probe's regularization strength is
chosen via five-fold cross-validation within \(\mathcal{D}_{\mathrm{tr}}\)
and then fixed, while \(\mathcal{D}^{A}_{\mathrm{ev}}\) and
\(\mathcal{D}^{B}_{\mathrm{ev}}\) remain strictly held out for layer
selection and threshold fitting, respectively. Because the layer and
calibration pipeline are held fixed, only the readout direction differs
between the two rows.

\begin{table}[!htbp]
\centering
\setlength{\tabcolsep}{5pt}
\renewcommand{\arraystretch}{1.05}
\caption{Difference-of-means direction versus trained logistic probe at the selected layer. Selection-pool AUROC is measured on held-out TWIN data; FGVQA mAUROC is reported for the uncalibrated projection score $p$ (whereas Tab.~\ref{tab:margin_ablation} reports calibrated $\mathrm{frac}$ mAUROC), and FGVQA Acc.\ uses the calibrated score.}
\label{tab:probe}
\resizebox{\columnwidth}{!}{%
\begin{tabular}{llrrrr}
\toprule
Model & Direction & Sel.-pool & FGVQA & FGVQA & $\cos$ \\
      &           & AUROC     & mAUROC ($p$) & Acc.\,(\%) & w/ $\hat{r}$ \\
\midrule
\multirow{3}{*}{Qwen2.5-VL-3B}
 & Discriminative diff.\ of means & 0.8178 & 0.9359 & 80.18 & -- \\
 & Logistic probe ($C{=}0.1$)  & 0.9084 & 0.8334 & 75.22 & 0.094 \\
 & Difference                  & $+0.0906$ & $-0.1025$ & $-4.96$ & \\
\midrule
\multirow{3}{*}{InternVL3.5-1B}
 & Discriminative diff.\ of means & 0.7578 & 0.9105 & 79.15 & -- \\
 & Logistic probe ($C{=}0.1$)  & 0.8877 & 0.8093 & 66.68 & 0.213 \\
 & Difference                  & $+0.1299$ & $-0.1012$ & $-12.47$ & \\
\bottomrule
\end{tabular}}
\end{table}

Table~\ref{tab:probe} shows a clean reversal between in-domain and
out-of-domain evaluation. On the held-out TWIN selection pool, the probe
improves AUROC by \(+0.0906\) and \(+0.1299\) over difference-of-means; on
FGVQA, however, it drops \(0.1025\) and \(0.1012\) in macro AUROC and
\(4.96\) and \(12.47\) points in accuracy. In other words, the trained
probe overfits to the source (TWIN) distribution, exploiting source-specific
cues that aid in-domain separation but fail to transfer across domains.
This gap is not an artifact of threshold calibration: even with an oracle
threshold fitted on benchmark labels over the uncalibrated projection score \(p(x)\), difference-of-means reaches
\(88.07\%\) and \(84.02\%\), compared with \(77.67\%\) and \(74.68\%\) for
the probe. Nor is it finite-sample overfitting due to high dimensionality:
InternVL3.5-1B has half the hidden size of Qwen2.5-VL-3B (\(1024\) vs.\
\(2048\)), giving its probe twice as many samples per parameter
(\(n/d=2.0\) vs.\ \(1.0\)), yet it still gains more in-domain and loses
more out-of-domain.

Geometrically, the cosine similarity between the probe weights and the
difference-of-means direction is only \(0.094\) at layer~27 on
Qwen2.5-VL-3B (\(84.6^{\circ}\)) and \(0.213\) at layer~18 on
InternVL3.5-1B (\(77.7^{\circ}\)), dropping further to \(0.040\) at
layer~35 on Qwen2.5-VL-3B. Rather than refining the discriminative axis, the probe
rotates nearly orthogonal to it. Neither stronger regularization nor
re-selecting the layer fixes this transfer gap: cross-validation chooses
an interior regularization value (\(C{=}0.1\)) on both models, and the
probe's own best selection-pool layer is already layer~18 on
InternVL3.5-1B and layer~33 on Qwen2.5-VL-3B (worth only \(+0.0026\)
selection-pool AUROC over layer~27).

\section{Stage 2: Reference-Based Calibration}
\label{app:stage2}

\subsection{Invariance of \textrm{frac} to an Affine Distortion}
\label{app:affine}

Across target domains, the uncalibrated projection score \(p(x)\) may undergo a
domain-specific affine distortion parameterized by a positive scale coefficient
\(\alpha > 0\) and an additive shift coefficient \(\beta\), mapping
\(p \mapsto \alpha\,p + \beta\). Because the query-conditioned references
\(p_{\mathrm{same}}(x)\) and \(p_{\mathrm{diff}}(x)\) (Eq.~\eqref{eq:anchors})
are computed with the same direction \(\hat{r}\) at the same layer \(l^{*}\) and
share the query image, they experience the same transformation. Evaluating
\(\mathrm{frac}(x)\) under this distortion yields
\begin{equation*}
\begin{aligned}
  \frac{(\alpha\,p+\beta)-(\alpha\,p_{\mathrm{diff}}+\beta)}
       {(\alpha\,p_{\mathrm{same}}+\beta)-(\alpha\,p_{\mathrm{diff}}+\beta)}
  &= \frac{\alpha\left(p-p_{\mathrm{diff}}\right)}
          {\alpha\left(p_{\mathrm{same}}-p_{\mathrm{diff}}\right)} \\
  &= \frac{p-p_{\mathrm{diff}}}{p_{\mathrm{same}}-p_{\mathrm{diff}}}.
\end{aligned}
\end{equation*}
Subtracting the different-object reference cancels the domain-specific shift \(\beta\) in
both the numerator and denominator, while dividing by the reference interval
cancels the scale coefficient \(\alpha\). Consequently, \(\mathrm{frac}(x)\) is
invariant to any positive affine transformation of the projection score,
allowing a decision threshold \(\lambda\) fitted on the source domain to
transfer directly to the target domain. Because real domain shifts are only
approximately affine, this cancellation is partial in practice; the residual
transfer gap is evaluated in Sec.~\ref{sec:results}.

\subsection{Choice of the Same-Object Reference}
\label{app:psame}

The same-object reference \(p_{\mathrm{same}}\) can be constructed using any
identity-preserving transform. Table~\ref{tab:psame} compares four such
transforms (\texttt{flip}, \texttt{crop50}, \texttt{jitter}, and
\texttt{rot15}) against an \texttt{identity} control that pairs \(I_a\)
with itself. To avoid using any target labels, we select the transform by
accuracy on the source selection pool \(\mathcal{D}^{A}_{\mathrm{ev}}\)
with \(\lambda\) fitted on \(\mathcal{D}^{B}_{\mathrm{ev}}\), which
chooses \texttt{flip} on both models.

On FGVQA, performance varies little across transforms and no single choice
dominates both models: macro AUROC remains nearly flat
(\(0.9216\)--\(0.9274\) on Qwen2.5-VL-3B and \(0.8854\)--\(0.8933\) on
InternVL3.5-1B), and selecting via \(\mathcal{D}^{A}_{\mathrm{ev}}\) trails
the best benchmark transform by \(2.14\) points on Qwen2.5-VL-3B
(\texttt{jitter}, which itself has \(\pm 1.47\) draw s.d.) and only
\(0.15\) points on InternVL3.5-1B (\texttt{crop50}). The \texttt{identity}
control falls in the same range (\(81.02\%\) and \(79.15\%\)), making it a
viable alternative where horizontal flipping could alter text or logos.
Overall, the readout is insensitive to the specific same-object reference, and
we retain \texttt{flip} throughout as the deterministic choice preferred
on \(\mathcal{D}^{A}_{\mathrm{ev}}\).

\begin{table}[!htbp]
\centering
\setlength{\tabcolsep}{5pt}
\renewcommand{\arraystretch}{1.05}
\caption{\textbf{Same-object reference comparison.} Accuracy (\%) on the source selection pool ($\mathcal{D}^{A}_{\mathrm{ev}}$) and macro-averaged across FGVQA, using each reference's threshold fitted on the disjoint calibration pool ($\mathcal{D}^{B}_{\mathrm{ev}}$). Stochastic transforms are averaged over four draws.}
\label{tab:psame}
\footnotesize
\resizebox{\columnwidth}{!}{%
\begin{tabular}{lrcccc}
\toprule
& & \multicolumn{2}{c}{Qwen2.5-VL-3B} & \multicolumn{2}{c}{InternVL3.5-1B} \\
\cmidrule(lr){3-4}\cmidrule(lr){5-6}
Transform & Draws & $\mathcal{D}^{A}_{\mathrm{ev}}$ & FGVQA
                  & $\mathcal{D}^{A}_{\mathrm{ev}}$ & FGVQA \\
\midrule
identity (control) & 1 & 72.85 & 81.02 & 67.77 & 79.15 \\
flip (ours)        & 1 & \textbf{73.73} & 80.18 & \textbf{68.07} & 79.15 \\
crop50 & 4 & 73.29\,$\pm$\,0.30 & 80.46\,$\pm$\,1.03 & 67.36\,$\pm$\,0.63 & 79.30\,$\pm$\,0.23 \\
jitter & 4 & 73.12\,$\pm$\,0.28 & 82.32\,$\pm$\,1.47 & 67.60\,$\pm$\,0.39 & 79.11\,$\pm$\,0.06 \\
rot15  & 4 & 73.24\,$\pm$\,0.08 & 80.76\,$\pm$\,0.06 & 67.85\,$\pm$\,0.33 & 78.58\,$\pm$\,0.89 \\
\bottomrule
\end{tabular}}
\end{table}

\subsection{Number of Different-Object References}
\label{app:kdiff}

The different-object reference \(p_{\mathrm{diff}}\) averages the projection over \(k\)
fixed source images. Table~\ref{tab:kdiff} varies \(k\) from \(1\) to \(4\)
by adding images from a four-image pool in a fixed order. On the selection
pool \(\mathcal{D}^{A}_{\mathrm{ev}}\), accuracy increases monotonically
with \(k\) on InternVL3.5-1B (from \(67.58\%\) to \(70.21\%\)), but not on
Qwen2.5-VL-3B. On FGVQA, larger \(k\) does not consistently help either:
\(k{=}4\) achieves the highest accuracy on Qwen2.5-VL-3B (\(82.22\%\)) but
the lowest on InternVL3.5-1B (\(78.40\%\)).

Because adding images in a fixed order conflates the number of references
with which specific images are used, we also evaluated every \(k\)-image
subset drawn from the same four-image pool. At a fixed \(k\), changing the
subset shifts accuracy by up to \(1.34\) points on
\(\mathcal{D}^{A}_{\mathrm{ev}}\) and \(1.93\) points on FGVQA, comparable
to the differences across \(k\) in Tab.~\ref{tab:kdiff}. Thus, which
references are chosen matters roughly as much as how many. We therefore
fix \(k{=}2\) as a practical trade-off: averaging two images avoids
relying on a single arbitrary reference (as in \(k{=}1\)), requires half
as many different-object reference passes as \(k{=}4\), and remains stable
across both models.

\begin{table}[!htbp]
\centering
\setlength{\tabcolsep}{6pt}
\renewcommand{\arraystretch}{1.05}
\caption{\textbf{Number of different-object references.} Accuracy (\%) on the source selection pool ($\mathcal{D}^{A}_{\mathrm{ev}}$) and macro-averaged across FGVQA, using a threshold fitted on the disjoint calibration pool ($\mathcal{D}^{B}_{\mathrm{ev}}$). References are added in a fixed order.}
\label{tab:kdiff}
\footnotesize
\begin{tabular}{lcccc}
\toprule
& \multicolumn{2}{c}{Qwen2.5-VL-3B} & \multicolumn{2}{c}{InternVL3.5-1B} \\
\cmidrule(lr){2-3}\cmidrule(lr){4-5}
$k$ & $\mathcal{D}^{A}_{\mathrm{ev}}$ & FGVQA
    & $\mathcal{D}^{A}_{\mathrm{ev}}$ & FGVQA \\
\midrule
1        & 73.83 & 79.82 & 67.58 & 79.18 \\
2 (ours) & 73.73 & 80.18 & 68.07 & 79.15 \\
3        & 72.95 & 78.83 & 68.85 & 79.47 \\
4        & \textbf{74.41} & 82.22 & \textbf{70.21} & 78.40 \\
\bottomrule
\end{tabular}
\end{table}

\subsection{Alternative Different-Object Reference}
\label{app:anchor}

By default, \(p_{\mathrm{diff}}\) uses \(k{=}2\) fixed images from the
TWIN source pool, shared across all queries. An alternative is to draw
the different-object reference directly from the target benchmark split
being calibrated: such in-domain negatives are harder and match the
target domain's visual statistics, though they require accessing other
test images rather than scoring each query in isolation. We evaluate
this alternative on FGVQA using one in-domain reference per item
(deterministically taking the first image of the item 37 positions ahead
in the same source list, while keeping the item's own question text so
no item is paired with itself). As shown in Tab.~\ref{tab:anchor}, the
effect is inconsistent across models: in-domain references raise
accuracy slightly on Qwen2.5-VL-3B (\(80.18\% \to 81.12\%\)) but reduce
it sharply on InternVL3.5-1B (\(79.15\% \to 72.57\%\)). We therefore
retain the fixed TWIN references, which maintain consistent provenance
across sources and evaluate each test item strictly on its own.
 
\begin{table}[!htbp]
\centering
\setlength{\tabcolsep}{5pt}
\renewcommand{\arraystretch}{1.05}
\caption{Effect of the different-object reference source on FGVQA accuracy (\%).}
\label{tab:anchor}
\resizebox{0.75\columnwidth}{!}{%
\begin{tabular}{lrr}
\toprule
Model & TWIN reference & In-domain reference \\
\midrule
Qwen2.5-VL-3B  & 80.18 & 81.12 \\
InternVL3.5-1B & 79.15 & 72.57 \\
\bottomrule
\end{tabular}}
\end{table}

\subsection{Cost of the Shared Threshold}
\label{app:threshold}

In our protocol, a single shared threshold \(\lambda\) is fitted on the
source split \(\mathcal{D}_{\mathrm{ev}}^{B}\) (TWIN) and applied unchanged
across all target sources. To measure the cost of this transfer directly, we
compare against an oracle upper bound that fits a separate threshold on each
source's own benchmark labels. Because per-source fitting avoids distribution
shift and produces better-calibrated boundaries, it raises macro accuracy by
\(7.70\) points on Qwen2.5-VL-3B (\(80.18\% \to 87.88\%\)) and \(2.68\)
points on InternVL3.5-1B (\(79.15\% \to 81.83\%\);
Tab.~\ref{tab:threshold_transfer}).

These gains are not spread evenly across sources. On Qwen2.5-VL-3B, CUB
(\(16.90\) points) and ILIAS (\(11.90\) points) together account for \(62\%\)
of the total gap across all six sources; on InternVL3.5-1B, ILIAS alone
(\(11.40\) points) accounts for \(71\%\). Across the remaining non-TWIN
sources, the shared threshold costs between \(0.90\) and \(6.00\) points,
while TWIN shows zero gap because it matches the fitting distribution.
Overall, ILIAS is the hardest source for both models and the setting where a
single shared threshold transfers least reliably.

The CUB row also explains the sole source where \ourmethod{} trails the
native answer on Qwen2.5-VL-3B in Tab.~\ref{tab:fgvqa_main} (\(78.60\%\)
vs.\ \(87.90\%\), a \(9.30\)-point drop). On closer inspection, the two
scores rank CUB pairs almost identically (AUROC \(0.9829\) vs.\ \(0.9841\)),
and under a per-source oracle threshold both reach roughly \(95.5\%\). The
deficit is therefore purely one of threshold placement under domain shift
rather than weaker separability.

\begin{table}[!htbp]
\centering
\setlength{\tabcolsep}{3.2pt}
\renewcommand{\arraystretch}{1.05}
\caption{\textbf{Cost of sharing one threshold across FGVQA sources.} Raw accuracy (\%) with the shared TWIN-fitted threshold and with a separate source-specific oracle threshold; $\Delta$ is the transfer cost.}
\label{tab:threshold_transfer}
\resizebox{\columnwidth}{!}{%
\begin{tabular}{lrrrcrrr}
\toprule
& \multicolumn{3}{c}{Qwen2.5-VL-3B ($l^{*}{=}27$)} & & \multicolumn{3}{c}{InternVL3.5-1B ($l^{*}{=}18$)} \\
\cmidrule(lr){2-4}\cmidrule(lr){6-8}
Source & Shared & Oracle & $\Delta$ & & Shared & Oracle & $\Delta$ \\
\midrule
CUB        & 78.60 & 95.50 & 16.90 & & 83.10 & 84.00 &  0.90 \\
ILIAS      & 67.90 & 79.80 & 11.90 & & 68.90 & 80.30 & 11.40 \\
Landmarks  & 89.00 & 95.00 &  6.00 & & 84.00 & 85.00 &  1.00 \\
MET        & 85.90 & 91.40 &  5.50 & & 85.70 & 86.90 &  1.20 \\
INQUIRE    & 83.60 & 89.50 &  5.90 & & 80.70 & 82.30 &  1.60 \\
TWIN       & 76.10 & 76.10 &  0.00 & & 72.50 & 72.50 &  0.00 \\
\midrule
\textsc{Mean} & \textbf{80.18} & 87.88 & 7.70 & & \textbf{79.15} & 81.83 & 2.68 \\
\bottomrule
\end{tabular}}
\end{table}

The transfer gap in Tab.~\ref{tab:threshold_transfer} conflates two effects: target sources preferring different boundaries, and estimating \(\lambda\) on TWIN rather than on target data. To separate them, Tab.~\ref{tab:sharedcost} evaluates two diagnostic estimators on the same scores.\footnote{Tab.~\ref{tab:threshold_transfer} uses the \(0.05\)-step grid of the published pipeline, whereas Tab.~\ref{tab:sharedcost} uses a fine grid, raising the per-source oracle of \ourmethod{} slightly from \(87.88\%\) to \(88.15\%\) on Qwen2.5-VL-3B and from \(81.83\%\) to \(82.60\%\) on InternVL3.5-1B while leaving \(\lambda\) unchanged.} The \emph{best shared} constant maximizes macro accuracy across all six test sources, giving an oracle floor on what any single threshold must cost. The \emph{leave-one-domain-out} (LODO) estimator fits a constant on five sources and evaluates on the sixth, rotating across all six (used only as an intermediate diagnostic, since our protocol uses no target labels). On Qwen2.5-VL-3B, \ourmethod{} loses only \(2.22\) points under the best shared constant and \(3.08\) under LODO, compared to \(7.70\) under the TWIN-fitted \(\lambda\), showing that most of Qwen's transfer cost comes from fitting \(\lambda\) on TWIN rather than disagreement among the target sources. On InternVL3.5-1B, by contrast, the TWIN-fitted \(\lambda\) (\(79.15\%\)) already matches LODO (\(78.98\%\)) and sits within \(0.57\) points of the best-shared floor (\(79.72\%\)).

Comparing the three scores in Tab.~\ref{tab:sharedcost} isolates what Stage-2 reference calibration adds beyond Stage~1. On Qwen2.5-VL-3B, all three scores reach nearly identical per-source oracle accuracy (\(87.98\%\) to \(88.15\%\)), so every difference under a shared constant reflects threshold transfer rather than separability. Under LODO, \ourmethod{} cuts the shared-threshold cost to \(3.08\) points, roughly half the native margin's \(6.55\) points and below the uncalibrated projection's \(4.28\) points. The contrast is even sharper on InternVL3.5-1B: although the raw projection achieves a slightly higher per-source oracle than \ourmethod{} (\(84.15\%\) vs.\ \(82.60\%\)), it loses \(9.42\) points under LODO and the native margin loses \(22.55\) points, whereas \ourmethod{} loses only \(3.62\) points and delivers the highest shared-threshold accuracy (\(78.98\%\) LODO and \(79.72\%\) best shared).

This reduction is not uniform across sources. On Qwen2.5-VL-3B, relative to the native margin under its best shared constant, \ourmethod{} lowers the cost on ILIAS from \(13.50\) to \(1.00\) points and on TWIN from \(8.20\) to \(4.40\) points, while raising it on CUB from \(0.90\) to \(6.30\) points (the deficit noted above). Across both models, however, reference calibration substantially narrows the cross-domain gap, making a single shared threshold far more reliable than on either uncalibrated score.
\begin{table}[!htbp]
\centering
\setlength{\tabcolsep}{4pt}
\renewcommand{\arraystretch}{1.05}
\caption{\textbf{What one shared threshold costs, by score.} Raw accuracy (\%) on FGVQA, macro over the six sources, for the two base models at their selected layers, $l^{*}{=}27$ and $l^{*}{=}18$. \emph{Per-source oracle} fits a separate threshold on each source's own labels. \emph{Best shared} is the single constant maximising macro accuracy over all six sources; it is an oracle and hence a floor on the cost of any constant. \emph{LODO} fits the constant on five sources and evaluates on the sixth, rotating. $\Delta$ is the cost against the per-source oracle.}
\label{tab:sharedcost}
\resizebox{\columnwidth}{!}{%
\begin{tabular}{llrrrrr}
\toprule
& & Per-source & \multicolumn{2}{c}{Best shared} & \multicolumn{2}{c}{LODO} \\
\cmidrule(lr){4-5}\cmidrule(lr){6-7}
Model & Score & oracle & Acc & $\Delta$ & Acc & $\Delta$ \\
\midrule
\multirow{3}{*}{Qwen2.5-VL-3B}
 & Native margin $s$          & 87.98 & 83.95 & 4.03 & 81.43 & 6.55 \\
 & Projection $p_{l^{*}}$     & 88.15 & 85.22 & 2.93 & 83.87 & 4.28 \\
 & \textbf{\ourmethod} (frac) & 88.15 & \textbf{85.93} & \textbf{2.22} & \textbf{85.07} & \textbf{3.08} \\
\midrule
\multirow{3}{*}{InternVL3.5-1B}
 & Native margin $s$          & 82.15 & 68.80 & 13.35 & 59.60 & 22.55 \\
 & Projection $p_{l^{*}}$     & \textbf{84.15} & 78.03 & 6.12 & 74.73 & 9.42 \\
 & \textbf{\ourmethod} (frac) & 82.60 & \textbf{79.72} & \textbf{2.88} & \textbf{78.98} & \textbf{3.62} \\
\bottomrule
\end{tabular}}
\end{table}

\subsection{Applying the Reference Calibration to the Native Margin}
\label{app:margin}

The calibrated-margin baselines in Tab.~\ref{tab:margin_ablation} apply
the exact Stage~2 pipeline of \ourmethod{}, the same reference images,
answer-token mass gate, and threshold-fitting split
\(\mathcal{D}_{\mathrm{ev}}^{B}\), directly to the logit-lens margin
\(s_l(x)\), without fitting a discriminative direction.

Unlike the estimated projection, the logit-lens margin gains no advantage
from intermediate layers. On the TWIN selection pool
\(\mathcal{D}_{\mathrm{ev}}^{A}\), the margin's AUROC-maximizing depth is
the final output layer for both models (\(l_{\mathrm{best}}{=}35\) of \(36\)
for Qwen2.5-VL-3B and \(l_{\mathrm{best}}{=}27\) of \(28\) for
InternVL3.5-1B), where its uncalibrated benchmark macro AUROC matches the output-layer
value. Calibrating \(s_l(x)\) at the shallower projection layer
(\(l^{*}{=}27\) and \(l^{*}{=}18\)) degrades its ranking and adds only
\(0.70\) and \(1.25\) points over the uncalibrated native answer; even at
its own output layer \(l_{\mathrm{best}}\), calibration raises accuracy by
\(3.50\) and \(3.75\) points, still well below \ourmethod{}
(Tab.~\ref{tab:margin_ablation}).

Comparing each score at its preferred layer separates ranking from
transfer. Before calibration, the intermediate-layer projection
\(p_{l^{*}}\) matches the output-layer margin \(s(x)\) on FGVQA for
Qwen2.5-VL-3B (\(0.9359\) vs.\ \(0.9357\) macro AUROC) and improves on it
for InternVL3.5-1B (\(0.9105\) vs.\ \(0.8909\);
Tab.~\ref{tab:fgvqa_main}); on NearID, where the native margin is weakest,
it lifts macro AUROC by \(+0.048\) on Qwen3-VL-4B and \(+0.055\) on
Qwen3-VL-8B (Tab.~\ref{tab:nearid}). On FGVQA, once reference calibration
is applied, the estimated projection at \(l^{*}\) transfers markedly
better than the output-layer margin, by \(2.98\) points on Qwen2.5-VL-3B
(\(80.18\%\) vs.\ \(77.20\%\), despite nearly identical calibrated AUROCs
of \(0.9274\) and \(0.9241\)) and by \(8.18\) points on InternVL3.5-1B
(\(79.15\%\) vs.\ \(70.97\%\); Tab.~\ref{tab:margin_ablation}). Reading
along the estimated direction at the selected layer \(l^{*}\) thus buys
cross-source threshold transfer even when raw separability is already
matched.
\subsection{Source-Fitted Thresholds on the Raw Scores}
\label{app:srcthresh}

Following the same protocol used to fit \(\lambda\) for \(\mathrm{frac}(x)\),
we fit scalar thresholds directly on the uncalibrated scores by maximizing
accuracy on \(\mathcal{D}^{B}_{\mathrm{ev}}\): \(\hat{\omega}\) for the
native margin \(s(x)\) and \(\hat{\theta}\) for the raw projection \(p(x)\)
(\cref{fig:thresh}). Both thresholds fit the source pool well, on
Qwen2.5-VL-3B, \(\hat{\omega}\) and \(\hat{\theta}\) reach \(75.49\%\) and
\(76.76\%\) on \(\mathcal{D}^{B}_{\mathrm{ev}}\), above the zero threshold's
\(73.34\%\), yet transfer unreliably across FGVQA (\cref{tab:srcthresh}).
Because \(\mathcal{D}^{B}_{\mathrm{ev}}\) comes from TWIN, TWIN is the only
source where both constants improve over \(s>0\) on both models
(\(74.00\% \to 75.00\%/75.20\%\) on Qwen2.5-VL-3B and
\(66.50\% \to 70.50\%/71.70\%\) on InternVL3.5-1B). Beyond TWIN, raw
source-fitted thresholds degrade unevenly: on Qwen2.5-VL-3B, both drop on
every remaining source (by up to \(15.7\) and \(18.0\) points on Landmarks),
finishing \(15.6\)--\(15.7\) points below \ourmethod{} on average; on
InternVL3.5-1B, they help on some sources but still trail \ourmethod{} by
\(9.4\)--\(11.1\) points.

NearID serves as the in-distribution control. Because its source pool is
drawn from NearID's own training split, matching the target distribution
and prompt, a constant threshold \(\hat{\theta}\) fitted on
\(\mathcal{D}^{B}_{\mathrm{ev}}\) transfers cleanly, reaching \(74.16\%\)
balanced accuracy against \ourmethod{}'s \(74.51\%\) on Qwen3-VL-4B and
\(70.80\%\) against \(69.67\%\) on Qwen3-VL-8B
(Tab.~\ref{tab:nearid_full}). Taken together, the two benchmarks show that a
constant threshold suffices on these Qwen3-VL runs, where a matched source
pool is available (NearID), whereas Stage~2 reference calibration is what
enables a source-fitted threshold to transfer under domain shift (FGVQA). A
matched source pool is not on its own sufficient for a constant to be
competitive: where per-instance score offsets are large, reference calibration
still adds substantially in distribution, by \(4.88\) points over
\(\hat\theta\) on InternVL3.5-8B (App.~\ref{app:ivlnearid}).

\begin{table}[!htbp]
\centering
\setlength{\tabcolsep}{4pt}
\renewcommand{\arraystretch}{1.15}
\caption{\textbf{Per-source accuracy (\%) with source-fitted thresholds.} FGVQA raw accuracy. $\hat\omega$ and $\hat\theta$ are constant thresholds on $s$ and $p$, fitted on $\mathcal{D}^{B}_{\mathrm{ev}}$ (the filled markers in Fig.~\ref{fig:thresh}); TWIN (underlined column) is the only source matching the threshold-fitting distribution.}
\label{tab:srcthresh}
\resizebox{\columnwidth}{!}{%
\begin{tabular}{llrrrrrrr}
\toprule
Model & Score & CUB & ILIAS & Landm. & MET & INQ. & \underline{TWIN} & \textsc{Mean} \\
\midrule
 & $s>0$                       & 87.90 & 53.20 & 75.30 & 85.30 & 66.50 & 74.00 & 73.70 \\
 & $s>\hat\omega$              & 75.80 & 51.00 & 59.60 & 71.40 & 55.00 & 75.00 & 64.63 \\
 & $p>\hat\theta$              & 74.60 & 51.20 & 57.30 & 72.90 & 55.80 & 75.20 & 64.50 \\
\multirow{-4}{*}{Qwen2.5-VL-3B} & \textbf{\ourmethod} & 78.60 & 67.90 & 89.00 & 85.90 & 83.60 & 76.10 & \textbf{80.18} \\
\midrule
 & $s>0$                       & 72.90 & 53.20 & 55.90 & 70.40 & 84.40 & 66.50 & 67.22 \\
 & $s>\hat\omega$              & 64.80 & 55.50 & 59.30 & 76.40 & 81.60 & 70.50 & 68.02 \\
 & $p>\hat\theta$              & 84.30 & 61.10 & 59.70 & 76.30 & 65.20 & 71.70 & 69.72 \\
\multirow{-4}{*}{InternVL3.5-1B} & \textbf{\ourmethod} & 83.10 & 68.90 & 84.00 & 85.70 & 80.70 & 72.50 & \textbf{79.15} \\
\bottomrule
\end{tabular}}
\end{table}

\subsection{Pair-Order Invariance}
\label{app:order}

Because both references in \(\mathrm{frac}(x)\) are anchored on the first image \(I_a\) (Sec.~\ref{sec:frac}), the calibrated score is asymmetric even though the same-object question is symmetric. To test whether our results depend on input ordering, we rebuild the entire FGVQA benchmark with every image pair reversed and assign the second image the anchoring role: \(p(x)=p(I_b,I_a)\), \(p_{\mathrm{same}}(x)=p(I_b,\mathrm{flip}(I_b))\), and \(p_{\mathrm{diff}}(x)=\frac{1}{k}\sum_j p(I_b,g_j)\) using the same two fixed references \(g_j\). Because FGVQA prompts never refer to images by position, reversing the pair preserves both the question and the ground-truth label. The direction \(\hat{r}\), selected layer \(l^{*}\), and threshold \(\lambda\) remain fixed at their default TWIN-fitted values, leaving pair ordering as the only free variable.

Table~\ref{tab:order} reports the effect of reversal. Macro accuracy shifts by \(-0.48\) points on Qwen2.5-VL-3B and \(-0.88\) points on InternVL3.5-1B, while macro AUROC changes by \(-0.0020\) and \(-0.0065\), respectively. At the per-source level, the shifts are mixed in sign rather than systematically favoring either ordering: all six sources move by at most \(1.6\) points on Qwen2.5-VL-3B, and five of the six move by at most \(1.0\) point on InternVL3.5-1B, with TWIN as the sole exception at \(-3.80\) points.

At the item level, \(16.3\%\) of pairs on Qwen2.5-VL-3B and \(15.2\%\) on InternVL3.5-1B switch sides of \(\lambda\) under reversal. However, these flips are nearly evenly balanced between gains and losses, with \(7.9\%\) gained versus \(8.4\%\) lost on Qwen2.5-VL-3B and \(7.2\%\) gained versus \(8.1\%\) lost on InternVL3.5-1B, indicating random score noise rather than a systematic preference for one ordering. The only noticeably one-sided split occurs on InternVL3.5-1B TWIN, where \(10.5\%\) of items are lost against \(6.7\%\) gained, directly accounting for its \(3.80\)-point drop.

\paragraph{Symmetrized readout.}
Averaging both orderings, \(\tfrac{1}{2}[\mathrm{frac}(I_a,I_b)+\mathrm{frac}(I_b,I_a)]\), enforces exact order invariance by construction. With \(\lambda\) kept at its forward-fitted value, symmetrization improves over either single ordering, raising macro AUROC from \(0.9274\) to \(0.9410\) on Qwen2.5-VL-3B and from \(0.8889\) to \(0.9083\) on InternVL3.5-1B, and raw accuracy from \(80.18\%\) to \(81.78\%\) and \(79.15\%\) to \(80.65\%\). Outperforming both orderings rather than landing between them confirms that \(\mathrm{frac}\) has no systematic preference for one order and that averaging reduces score variance. Because rebuilding both references from \(I_b\) roughly doubles the inference cost (from \(7.24\times\) to approximately \(14\times\) on Qwen2.5-VL-3B, App.~\ref{app:cost}), we retain the single-ordering protocol as our default and report symmetrization as an optional exact-invariance mode.

\begin{table}[!htbp]
\centering
\caption{\textbf{Effect of reversing pair order} (\%). The reversed setting swaps $(I_a,I_b)$ and builds both references from $I_b$; the direction, layer, and threshold are unchanged.}
\label{tab:order}
\resizebox{\columnwidth}{!}{%
\begin{tabular}{llrrrrrrrr}
\toprule
Model & Order & CUB & ILIAS & Landm. & MET & INQ. & TWIN & \textsc{Mean} & mAUROC \\
\midrule
 & Forward  & 78.60 & 67.90 & 89.00 & 85.90 & 83.60 & 76.10 & \textbf{80.18} & 0.9274 \\
 & Reversed & 77.10 & 69.50 & 88.50 & 84.60 & 82.20 & 76.30 & \textbf{79.70} & 0.9254 \\
\multirow{-3}{*}{Qwen2.5-VL-3B} & $\Delta$ & $-1.50$ & $+1.60$ & $-0.50$ & $-1.30$ & $-1.40$ & $+0.20$ & $-0.48$ & $-0.0020$ \\
\midrule
 & Forward  & 83.10 & 68.90 & 84.00 & 85.70 & 80.70 & 72.50 & \textbf{79.15} & 0.8889 \\
 & Reversed & 82.10 & 68.60 & 84.30 & 85.10 & 80.80 & 68.70 & \textbf{78.27} & 0.8824 \\
\multirow{-3}{*}{InternVL3.5-1B} & $\Delta$ & $-1.00$ & $-0.30$ & $+0.30$ & $-0.60$ & $+0.10$ & $-3.80$ & $-0.88$ & $-0.0065$ \\
\bottomrule
\end{tabular}}
\end{table}

\subsection{Task Wording and the Same-Object Reference}
\label{app:taskword}

Because raw projection scores vary across domains, \ourmethod{} maps each query onto a normalized scale anchored by \(p_{\mathrm{diff}}\) at \(0\) and \(p_{\mathrm{same}}\) at \(1\), allowing a single threshold \(\lambda\), fitted once on the source pool and shared across all six FGVQA sources, to separate positives from negatives. However, these six sources do not ask identical questions (App.~\ref{app:prompt}): TWIN, ILIAS, Landmarks, and MET test instance identity (identical products, landmarks, or artworks), whereas CUB and INQUIRE test species-level category identity. Because \(p_{\mathrm{same}} = p(I_a,\mathrm{flip}(I_a))\) pairs an image with a flipped copy of itself, it anchors \(1.0\) at exact instance identity, raising a natural concern that same-species pairs of different individuals might sit far below \(1.0\) and be miscalibrated.

Table~\ref{tab:placement} tests this concern via the median \(\mathrm{frac}\) of true positives in each source. Although positives sit well below \(1.0\) everywhere (\(0.57\)--\(0.84\) on Qwen2.5-VL-3B and \(0.19\)--\(0.46\) on InternVL3.5-1B), the misplacement does not track task wording. First, species-level positives do not land lower than instance-level positives on either model: on Qwen2.5-VL-3B the two group means are nearly identical (\(0.7764\) vs.\ \(0.7644\)), and on InternVL3.5-1B species positives sit higher (\(0.4533\) vs.\ \(0.3376\)). Second, the worst-placed source on both models is ILIAS, where \(62.4\%\) and \(61.4\%\) of positives fall below \(\lambda\), even though ILIAS shares TWIN's product-identity definition (App.~\ref{app:prompt}). Third, CUB and INQUIRE reverse direction across models under unchanged prompts: relative to the native margin, \ourmethod{} loses \(9.30\) points on CUB with Qwen2.5-VL-3B but gains \(10.20\) points with InternVL3.5-1B, while on INQUIRE it gains \(17.10\) points on Qwen2.5-VL-3B and loses \(3.70\) points on InternVL3.5-1B. Together, these patterns align with visual distribution shift away from the TWIN fitting pool (App.~\ref{app:srcthresh}, Tab.~\ref{tab:threshold_transfer}), where TWIN has zero oracle-threshold gap while ILIAS, using nearly identical wording on a different product distribution, incurs gaps of \(11.90\) and \(11.40\) points.

Decomposing accuracy into true-positive rate (TPR), true-negative rate (TNR), and class bias (\(\mathrm{TPR}-\mathrm{TNR}\)) in Tab.~\ref{tab:operating} shows where \ourmethod{}'s gains originate. The native margin \(s(x)>0\) strongly under-predicts \emph{same} on five of the six sources in both models, with an identical macro bias of \(-38\) points. ILIAS is the extreme case, collapsing to near majority-class rejection across both architectures (\(6.8\%\) and \(6.4\%\) TPR against \(99.6\%\) and \(100.0\%\) TNR, yielding \(53.20\%\) accuracy on both). \ourmethod{} improves accuracy almost entirely by recovering true positives: macro TPR rises from \(54.8\%\) to \(66.2\%\) on Qwen2.5-VL-3B and from \(48.3\%\) to \(73.2\%\) on InternVL3.5-1B, while macro TNR shifts by only \(+1.5\) and \(-1.0\) points. At the same time, it compresses the cross-source bias spread from \(119\) to \(62\) points on Qwen2.5-VL-3B and from \(142\) to \(81\) points on InternVL3.5-1B, moving all six sources closer to a common operating point.

This decomposition also explains the cross-model reversal on CUB and INQUIRE. On each model, exactly one source ends up with a larger \(|\text{bias}|\) under \ourmethod{} than under the native margin, and it is the exact source that loses accuracy: CUB on Qwen2.5-VL-3B (\(-20\) to \(-40\), \(-9.30\) points) and INQUIRE on InternVL3.5-1B (\(+7\) to \(+20\), \(-3.70\) points). The two sources swap roles because the native margin starts with opposite-signed biases across models (CUB sits at \(-20\) on Qwen2.5-VL-3B versus \(+48\) on InternVL3.5-1B, and INQUIRE at \(-65\) versus \(+7\)). Because InternVL3.5-1B is already nearly balanced on INQUIRE, there are few missed positives to recover and recentering overshoots. The reversal is therefore driven by where each model's native answer head starts, not by the unchanged task wording.
\begin{table}[!htbp]
\centering
\setlength{\tabcolsep}{4.5pt}
\renewcommand{\arraystretch}{1.1}
\caption{\textbf{Positive-pair scores within the reference interval.} Median $\mathrm{frac}$ and percentage below $\lambda$ for each FGVQA source, at the selected layer and threshold. Question denotes the identity type assessed by each source. ${<}\lambda$ is one minus \ourmethod{}'s true-positive rate and TNR is its true-negative rate, so the two columns together give its operating point on each source; Tab.~\ref{tab:operating} compares them against the native decision.}
\label{tab:placement}
\resizebox{\columnwidth}{!}{%
\begin{tabular}{llrrrrrr}
\toprule
 & & \multicolumn{3}{c}{Qwen2.5-VL-3B} & \multicolumn{3}{c}{InternVL3.5-1B} \\
\cmidrule(lr){3-5}\cmidrule(lr){6-8}
Source & Question & Med. & $<\lambda$ & TNR & Med. & $<\lambda$ & TNR \\
\midrule
CUB       & category & 0.7114 & 41.6 & 98.8 & 0.4514 &  8.6 & 74.8 \\
INQUIRE   & category & 0.8414 & 27.4 & 94.6 & 0.4552 &  9.2 & 70.6 \\
\midrule
ILIAS     & instance & 0.5716 & 62.4 & 98.2 & 0.1873 & 61.4 & 99.2 \\
Landmarks & instance & 0.8352 & 20.6 & 98.6 & 0.3779 & 26.2 & 94.2 \\
MET       & instance & 0.8371 & 27.0 & 98.8 & 0.4541 & 24.2 & 95.6 \\
TWIN      & instance & 0.8138 & 23.6 & 75.8 & 0.3310 & 31.2 & 76.2 \\
\midrule
\multicolumn{2}{l}{Mean, category} & 0.7764 & & & 0.4533 & & \\
\multicolumn{2}{l}{Mean, instance} & 0.7644 & & & 0.3376 & & \\
\bottomrule
\end{tabular}}
\end{table}

\begin{table}[!htbp]
\centering
\setlength{\tabcolsep}{3.4pt}
\renewcommand{\arraystretch}{1.05}
\caption{\textbf{Where the accuracy change comes from.} True-positive and true-negative rates (\%) per FGVQA source for the native decision $s(x)>0$ and for \ourmethod{} at $\lambda$. Each source holds exactly $500$ positives and $500$ negatives, so accuracy is the mean of the two rates; \emph{bias} is TPR${-}$TNR, and negative means the rule under-predicts \emph{same}. $\Delta$Acc is \ourmethod{} minus the native decision. The \ourmethod{} columns reproduce Tab.~\ref{tab:placement} and the shared-threshold column of Tab.~\ref{tab:threshold_transfer} exactly.}
\label{tab:operating}
\resizebox{\columnwidth}{!}{%
\begin{tabular}{lrrrrrrr}
\toprule
& \multicolumn{3}{c}{Native margin $s(x)>0$} & \multicolumn{3}{c}{\ourmethod} & \\
\cmidrule(lr){2-4}\cmidrule(lr){5-7}
Source & TPR & TNR & bias & TPR & TNR & bias & $\Delta$Acc \\
\midrule
\multicolumn{8}{l}{\emph{Qwen2.5-VL-3B} ($l^{*}{=}27$, $\lambda{=}0.65$)} \\
CUB       & 77.8 & 98.0 & $-20$ & 58.4 & 98.8 & $-40$ & $-9.30$ \\
INQUIRE   & 33.8 & 99.2 & $-65$ & 72.6 & 94.6 & $-22$ & $+17.10$ \\
ILIAS     &  6.8 & 99.6 & $-93$ & 37.6 & 98.2 & $-61$ & $+14.70$ \\
Landmarks & 50.8 & 99.8 & $-49$ & 79.4 & 98.6 & $-19$ & $+13.70$ \\
MET       & 72.6 & 98.0 & $-25$ & 73.0 & 98.8 & $-26$ & $+0.60$ \\
TWIN      & 86.8 & 61.2 & $+26$ & 76.4 & 75.8 & $+1$  & $+2.10$ \\
\textsc{Macro} & 54.8 & 92.6 & $-38$ & 66.2 & 94.1 & $-28$ & $+6.48$ \\
\midrule
\multicolumn{8}{l}{\emph{InternVL3.5-1B} ($l^{*}{=}18$, $\lambda{=}0.25$)} \\
CUB       & 97.0 & 48.8 & $+48$ & 91.4 & 74.8 & $+17$ & $+10.20$ \\
INQUIRE   & 88.0 & 80.8 & $+7$  & 90.8 & 70.6 & $+20$ & $-3.70$ \\
ILIAS     &  6.4 &100.0 & $-94$ & 38.6 & 99.2 & $-61$ & $+15.70$ \\
Landmarks & 11.8 &100.0 & $-88$ & 73.8 & 94.2 & $-20$ & $+28.10$ \\
MET       & 41.0 & 99.8 & $-59$ & 75.8 & 95.6 & $-20$ & $+15.30$ \\
TWIN      & 45.6 & 87.4 & $-42$ & 68.8 & 76.2 & $-7$  & $+6.00$ \\
\textsc{Macro} & 48.3 & 86.1 & $-38$ & 73.2 & 85.1 & $-12$ & $+11.93$ \\
\bottomrule
\end{tabular}}
\end{table}

\section{Inference Cost}
\label{app:cost}

Stage~2 adds three prefill-only passes to the query pass: one for
$p_{\mathrm{same}}$ and two for $p_{\mathrm{diff}}$. No tokens are
decoded. As shown in Tab.~\ref{tab:cost}, the total prefill cost is
$7.24\times$ the query pass for Qwen2.5-VL-3B and $4.47\times$ for
InternVL3.5-1B. The difference comes primarily from the reference
images: each $p_{\mathrm{diff}}$ pass costs $2.617\times$ a query pass
on Qwen2.5-VL-3B, compared with $1.229\times$ on InternVL3.5-1B, because the reference
images are larger than the benchmark images.

\begin{table}[!htbp]
\centering
\caption{\textbf{Prefill cost of reference comparisons}, relative to one query pass over the $6{,}000$ FGVQA items. All four passes are prefill-only.}
\label{tab:cost}
\resizebox{\columnwidth}{!}{%
\begin{tabular}{lrr}
\toprule
Pass & Qwen2.5-VL-3B & InternVL3.5-1B \\
\midrule
Query pair, $p(x)$                       & 1.000 & 1.000 \\
$p_{\mathrm{same}}$, the horizontal flip & 1.009 & 1.013 \\
$p_{\mathrm{diff}}$, each of $k=2$       & 2.617 & 1.229 \\
\midrule
\ourmethod, all four passes              & \textbf{7.243} & \textbf{4.471} \\
\bottomrule
\end{tabular}}
\end{table}

Because the cost is dominated by the reference images rather than by the
number of passes, it can be lowered by downscaling them. Re-running the two
\(p_{\mathrm{diff}}\) passes with the references resized to half and a quarter
of their linear size reduces the total from \(7.24\times\) to \(4.12\times\)
and \(3.35\times\) on Qwen2.5-VL-3B, while accuracy moves from \(80.18\%\) to
\(79.98\%\) and \(80.07\%\) and macro AUROC is unchanged at \(0.9274\); the
ordering is not monotonic in scale, which places both differences at the noise
level rather than on a resolution trend. At quarter scale a
\(p_{\mathrm{diff}}\) pass costs \(0.671\times\) a query pass, less than the
query pass itself, which carries two full-size images where the reference pass
carries one full-size and one small.

The reference passes are independent and can be issued in parallel.
All four are prefill-only, so \ourmethod{} avoids the sequential
decoding that a reasoning-first prompt requires, whose cost grows with
the length of the generated trace rather than with the prompt.

The reference passes depend only on the query image and can therefore
be reused across multiple candidate comparisons. On NearID, the
$25{,}438$ test pairs contain $1{,}162$ distinct query images $I_a$. Computing
the three reference passes once per query image gives an amortized cost of
$0.137$ reference passes per evaluated pair, instead of three passes
per pair without reuse.

\section{Sample Efficiency of the Two Labeled Fitting Steps}
\label{app:sampleeff}

We evaluate sample efficiency by independently reducing the labeled
pools used to fit the Stage~1 direction $\hat r_{l^*}$ and the Stage~2
threshold $\lambda$, and then reducing both together. Each pool is
subsampled to $50$, $100$, $250$, $500$ or $1{,}000$ pairs using
$20$ label-stratified draws. All other settings, including the selected
layer and the full evaluation set, remain unchanged. Results are
reported in Tab.~\ref{tab:sampleeff}.

For Stage~1, Qwen2.5-VL-3B is largely insensitive to the pool size:
even with $50$ pairs, its AUROC and accuracy remain close to the
full-pool results. InternVL3.5-1B is more sensitive: at $50$ pairs,
both metrics fall by approximately four points, with performance
recovering as the pool grows. Its AUROC is already close to the
full-pool result at $250$ pairs, while accuracy improves further
at larger sample sizes.

For Stage~2, reducing the calibration pool does not affect AUROC,
since changing the threshold cannot alter the ranking of scores.
Qwen2.5-VL-3B's accuracy remains close to its full-pool result across all
sample sizes. InternVL3.5-1B's accuracy is more affected, reaching
$77.42\%$ with $50$ calibration pairs, compared with $79.15\%$
with the full pool.

Reducing both pools simultaneously produces a similar pattern.
Qwen2.5-VL-3B remains stable even at $50$ pairs per stage, whereas InternVL3.5-1B
loses approximately $4.6$ accuracy points at this sample size.
Increasing the pools progressively recovers performance, with both
models approaching their full-pool results by $500$ pairs.

\begin{table}[!htbp]
\centering
\caption{\textbf{Sample efficiency of the two labeled fitting steps} on FGVQA. Entries are macro AUROC and raw macro accuracy (\%), reported as mean $\pm$ standard deviation over $20$ label-stratified draws.}
\label{tab:sampleeff}
\resizebox{\columnwidth}{!}{%
\begin{tabular}{llrrrr}
\toprule
 & & \multicolumn{2}{c}{Qwen2.5-VL-3B} & \multicolumn{2}{c}{InternVL3.5-1B} \\
\cmidrule(lr){3-4}\cmidrule(lr){5-6}
Subsampled & $n$ & mAUROC & Acc. & mAUROC & Acc. \\
\midrule
Full pools & 2048 / 1024 & 0.9274 & \textbf{80.18} & 0.8889 & \textbf{79.15} \\
\midrule
 & 50   & $0.9270${\scriptsize$\pm.0009$} & $79.94${\scriptsize$\pm1.68$} & $0.8493${\scriptsize$\pm.0740$} & $75.02${\scriptsize$\pm5.66$} \\
 & 100  & $0.9270${\scriptsize$\pm.0009$} & $79.85${\scriptsize$\pm1.00$} & $0.8777${\scriptsize$\pm.0202$} & $77.43${\scriptsize$\pm1.78$} \\
 & 250  & $0.9272${\scriptsize$\pm.0005$} & $80.26${\scriptsize$\pm0.73$} & $0.8871${\scriptsize$\pm.0034$} & $77.99${\scriptsize$\pm1.34$} \\
 & 500  & $0.9273${\scriptsize$\pm.0006$} & $80.14${\scriptsize$\pm0.24$} & $0.8871${\scriptsize$\pm.0028$} & $79.07${\scriptsize$\pm0.89$} \\
\multirow{-5}{*}{Stage 1, $\hat r_{l^{*}}$} & 1000 & $0.9272${\scriptsize$\pm.0005$} & $80.26${\scriptsize$\pm0.16$} & $0.8887${\scriptsize$\pm.0013$} & $78.67${\scriptsize$\pm1.27$} \\
\midrule
 & 50   & $0.9274$ & $80.94${\scriptsize$\pm3.62$} & $0.8889$ & $77.42${\scriptsize$\pm2.57$} \\
 & 100  & $0.9274$ & $81.47${\scriptsize$\pm3.00$} & $0.8889$ & $77.78${\scriptsize$\pm1.52$} \\
 & 250  & $0.9274$ & $80.90${\scriptsize$\pm1.90$} & $0.8889$ & $77.78${\scriptsize$\pm1.72$} \\
 & 500  & $0.9274$ & $80.54${\scriptsize$\pm1.57$} & $0.8889$ & $78.05${\scriptsize$\pm1.68$} \\
\multirow{-5}{*}{Stage 2, $\lambda$} & 1000 & $0.9274$ & $80.06${\scriptsize$\pm0.53$} & $0.8889$ & $79.15${\scriptsize$\pm0.00$} \\
\midrule
 & 50   & $0.9270${\scriptsize$\pm.0009$} & $80.17${\scriptsize$\pm2.69$} & $0.8493${\scriptsize$\pm.0740$} & $74.58${\scriptsize$\pm6.27$} \\
 & 100  & $0.9270${\scriptsize$\pm.0009$} & $79.60${\scriptsize$\pm3.61$} & $0.8777${\scriptsize$\pm.0202$} & $77.39${\scriptsize$\pm1.85$} \\
 & 250  & $0.9272${\scriptsize$\pm.0005$} & $81.01${\scriptsize$\pm1.75$} & $0.8871${\scriptsize$\pm.0034$} & $77.05${\scriptsize$\pm1.84$} \\
 & 500  & $0.9273${\scriptsize$\pm.0006$} & $80.33${\scriptsize$\pm1.42$} & $0.8871${\scriptsize$\pm.0028$} & $78.61${\scriptsize$\pm1.58$} \\
\multirow{-5}{*}{Both stages} & 1000 & $0.9272${\scriptsize$\pm.0005$} & $80.14${\scriptsize$\pm0.56$} & $0.8887${\scriptsize$\pm.0013$} & $78.74${\scriptsize$\pm1.10$} \\
\bottomrule
\end{tabular}}
\end{table}

\section{Reading After a Reasoning Trace}
\label{app:cot}

We conduct a separate auxiliary study on NearID with Qwen3-VL-4B to
test what happens when the readout is moved after a reasoning trace.
Under the reasoning-first (\emph{cues $\to$ answer}) JSON prompt of
App.~\ref{app:prompt}, the final prompt-token position carries only
$\sim 10^{-4}$ yes/no mass, and no layer passes the $\tau=0.10$
answer-token mass gate. We therefore examine the representation after
the reasoning trace, immediately before the emitted verdict. We let
the model generate freely, truncate the continuation immediately
before the \texttt{"answer"} field's value in the JSON output, and
perform a teacher-forced pass over the prompt and generated prefix. We
extract the residual-stream representation at this final prefix
position and re-estimate the direction $\hat r_l$ on
$\mathcal{D}_{\mathrm{tr}}$, since the readout is position-specific.
The post-trace position satisfies the answer-token mass gate: at
layer~24, the answer-token mass is $0.30$, and $13$ of the $17$
evaluated layers (layers~20--36) pass the gate, compared with none at
the final prompt-token position. The stable-layer rule selects
layer~24 for both the post-trace and answer-first settings, allowing
us to compare the two readout positions at the same depth. We evaluate
on the combined held-out source pools
$\mathcal{D}_{\mathrm{ev}} = \mathcal{D}^{A}_{\mathrm{ev}} \cup \mathcal{D}^{B}_{\mathrm{ev}}$
($5{,}159$ pairs), separate from the NearID benchmark test split;
$97.1\%$ of $\mathcal{D}_{\mathrm{tr}}$ pairs and $96.9\%$ of
$\mathcal{D}_{\mathrm{ev}}$ pairs ($5{,}001$ pairs) produce a trace
that reaches the \texttt{"answer"} field. The remaining pairs are
excluded from this separate auxiliary study because they have no
post-trace read position.

We report Stage~1 alone in this experiment. Applying Stage~2 would
require generating separate reasoning traces for the reference
comparisons, since each reference pass has its own input. We leave
this additional computation outside the scope of the experiment. On
the $5{,}001$ $\mathcal{D}_{\mathrm{ev}}$ pairs whose traces reach
the \texttt{"answer"} field, the post-trace discriminative readout
achieves an AUROC of $0.7527$, improving over the layer-24 logit-lens
margin $s_{24}$ ($0.6861$; cf.\ the final-layer native margin $s$ of
$0.6890$ at layer~36), but remaining below the answer-first readout
($0.8179$). Because this study is evaluated on
$\mathcal{D}_{\mathrm{ev}}$ rather than the NearID test split, these
absolute AUROC values should not be compared directly with the
test-set results in Tab.~\ref{tab:nearid}. The gap between the two
readout positions persists across the gated layer band
(layers~24--36), ranging from $0.062$ to $0.084$ in AUROC
(Tab.~\ref{tab:cot}). Thus, reading after the reasoning trace
preserves a discriminative signal and satisfies the answer-token mass
gate, but yields lower separability than reading at the answer-first
position.

\begin{table}[!htbp]
\centering
\caption{\textbf{Reading the latent verdict after a reasoning trace} on NearID with Qwen3-VL-4B. Both readouts are evaluated on the same $5{,}001$ held-out $\mathcal{D}_{\mathrm{ev}}$ pairs whose traces reach the \texttt{"answer"} field, not on the test split. The direction is refitted at each read position.}
\label{tab:cot}
\resizebox{\columnwidth}{!}{%
\begin{tabular}{rrlrrrr}
\toprule
 & \multicolumn{4}{c}{Post-trace} & \multicolumn{2}{c}{Answer-first} \\
\cmidrule(lr){2-5}\cmidrule(lr){6-7}
Layer & Mass & Gate & AUROC $p$ & AUROC $s_l$ & AUROC $p$ & $\Delta$ \\
\midrule
20 & 0.0004 & drop & 0.7504 & 0.6906 & 0.8308 & $-0.0805$ \\
21 & 0.0020 & drop & 0.7540 & 0.6942 & 0.8164 & $-0.0623$ \\
22 & 0.0018 & drop & 0.7546 & 0.6311 & 0.8029 & $-0.0483$ \\
23 & 0.0458 & drop & 0.7580 & 0.6238 & 0.8190 & $-0.0610$ \\
24 & 0.2983 & pass & \textbf{0.7527} & 0.6861 & \textbf{0.8179} & $-0.0652$ \\
25 & 0.2554 & pass & 0.7486 & 0.6649 & 0.8109 & $-0.0623$ \\
26 & 0.9374 & pass & 0.7476 & 0.6687 & 0.8168 & $-0.0692$ \\
27 & 0.2152 & pass & 0.7309 & 0.6228 & 0.8152 & $-0.0843$ \\
28 & 0.2293 & pass & 0.7456 & 0.6046 & 0.8148 & $-0.0692$ \\
29 & 0.2555 & pass & 0.7452 & 0.6606 & 0.8155 & $-0.0703$ \\
30 & 0.8498 & pass & 0.7303 & 0.6714 & 0.8101 & $-0.0799$ \\
31 & 0.9095 & pass & 0.7249 & 0.6717 & 0.8064 & $-0.0815$ \\
32 & 0.9899 & pass & 0.7263 & 0.7168 & 0.8071 & $-0.0808$ \\
33 & 0.9951 & pass & 0.7259 & 0.7146 & 0.8064 & $-0.0805$ \\
34 & 0.9985 & pass & 0.7187 & 0.6862 & 0.8015 & $-0.0828$ \\
35 & 0.9988 & pass & 0.7193 & 0.6827 & 0.8003 & $-0.0811$ \\
36 & 1.0000 & pass & 0.7170 & 0.6890 & 0.7918 & $-0.0748$ \\
\bottomrule
\end{tabular}}
\end{table}

\section{A Second Model Family on NearID}
\label{app:ivlnearid}

Because the main paper evaluates NearID only on Qwen3-VL (4B and 8B), we run the complete two-stage protocol unchanged on InternVL3.5-8B, which uses a different vision encoder, dynamic \(448^{2}\) image tiling (up to \(12\) tiles per image, versus Qwen's native dynamic resolution), and a different instruction-tuning recipe. Nothing is re-tuned: both arms use the exact same data splits (\(5{,}285\), \(2{,}576\), and \(2{,}583\) pairs from \(700/350/350\) instances for \(\mathcal{D}_{\mathrm{tr}}\), \(\mathcal{D}^{A}_{\mathrm{ev}}\), and \(\mathcal{D}^{B}_{\mathrm{ev}}\)), the same \(k=2\) fixed anchors from \(\mathcal{D}_{\mathrm{tr}}\), and the \emph{answer-first} prompt schema of Tab.~\ref{tab:prompt_schema}. Layer selection (App.~\ref{app:layer}) returns \(l^{*}=20\) for InternVL3.5-8B, with \(19\) of the \(25\) candidate layers clearing the \(\tau=0.10\) gate. As a pipeline check, recomputing the Qwen3-VL-4B arm reproduces Tab.~\ref{tab:nearid_full} exactly on all threshold-free metrics and within \(0.03\) points on the reference-calibrated rows.

\begin{table}[!htbp]
\centering
\caption{\textbf{The protocol on a second model family on NearID.} Balanced accuracy, SSR and PA in percent; AUROC macro-averaged over the seven distractor sources. \(\hat\omega\) and \(\hat\theta\) are constant thresholds on \(s\) and \(p_{l^{*}}\), both fitted on \(\mathcal{D}^{B}_{\mathrm{ev}}\); the oracle \(\omega\) is fitted on test labels and is shown only to bound what a constant can reach. Both arms use the \emph{answer-first} prompt schema of Tab.~\ref{tab:prompt_schema}, as in Tab.~\ref{tab:nearid_full}; each arm is read at its own selected layer, \(l^{*}=20\) for InternVL3.5-8B and \(l^{*}=24\) for Qwen3-VL-4B. Best per column within each model block in \textbf{bold}.}
\label{tab:ivl_nearid}
\resizebox{\columnwidth}{!}{%
\begin{tabular}{llrrrr}
\toprule
Model & Method & mAUROC & SSR\,(\%) & PA\,(\%) & Bal.\,Acc.\,(\%) \\
\midrule
\multirow{6}{*}{InternVL3.5-8B}
 & Native margin ($s$)                 & 0.6950 & 43.40 & 56.29 & 63.88 \\
 & \quad + source-fitted $\hat\omega$  & 0.6950 & 43.40 & 56.29 & 65.79 \\
 & \quad + oracle $\omega$             & 0.6950 & 43.40 & 56.29 & 66.00 \\
 & Projection ($p_{l^{*}}$)            & 0.7971 & \textbf{90.69} & \textbf{93.59} & --    \\
 & \quad + source-fitted $\hat\theta$  & 0.7971 & \textbf{90.69} & \textbf{93.59} & 73.16 \\
 & \textbf{+ \ourmethod}               & \textbf{0.8347} & 90.49 & 93.44 & \textbf{78.04} \\
\midrule
\multirow{6}{*}{Qwen3-VL-4B}
 & Native margin ($s$)                 & 0.7556 & 56.14 & 67.20 & 53.16 \\
 & \quad + source-fitted $\hat\omega$  & 0.7556 & 56.14 & 67.20 & 70.09 \\
 & \quad + oracle $\omega$             & 0.7556 & 56.14 & 67.20 & 70.39 \\
 & Projection ($p_{l^{*}}$)            & 0.8035 & \textbf{72.11} & 81.14 & --    \\
 & \quad + source-fitted $\hat\theta$  & 0.8035 & \textbf{72.11} & 81.14 & 74.13 \\
 & \textbf{+ \ourmethod}               & \textbf{0.8054} & 72.03 & \textbf{81.21} & \textbf{74.52} \\
\bottomrule
\end{tabular}}
\end{table}

Table~\ref{tab:ivl_nearid} confirms that the readout transfers and that the dissociation between the answer head and the residual stream is even wider on InternVL3.5-8B. Its native margin is weaker than Qwen3-VL-4B's (mAUROC \(0.6950\) vs.\ \(0.7556\), SSR \(43.40\%\) vs.\ \(56.14\%\)), yet its Stage-1 projection is substantially stronger on the threshold-invariant within-instance metrics (SSR \(90.69\%\) vs.\ \(72.11\%\), PA \(93.59\%\) vs.\ \(81.14\%\); App.~\ref{app:metrics}) and matches Qwen on mAUROC (\(0.7971\) vs.\ \(0.8035\)). Overall, \ourmethod{} recovers \(14.16\) points of balanced accuracy over the native decision \(s(x)>0\) (\(63.88\% \to 78.04\%\)).

The apparent gap between InternVL3.5-8B's high PA (\(93.59\%\)) and moderate mAUROC (\(0.7971\)) is explained by per-instance score offsets. Because PA compares pairs within a single instance while mAUROC pools pairs globally, per-instance baseline shifts depress mAUROC without affecting PA: subtracting each instance's mean score raises mAUROC by \(+0.0942\) to \(0.8913\) (versus \(+0.0609\) on Qwen3-VL-4B). This gap is not driven by generator artifacts, as per-generator PA at \(l^{*}=20\) spans only \(3.10\) points (\(92.50\%\) on SDXL at \(1024^{2}\) to \(95.60\%\) on SDXL), compared to \(19.10\) points on Qwen3-VL-4B. Crucially, Stage-2 reference normalization removes part of this per-instance offset, which explains why \ourmethod{} gains far more over the source-fitted constant \(\hat\theta\) on InternVL3.5-8B (\(+4.88\) points in balanced accuracy, \(78.04\%\) vs.\ \(73.16\%\)) than on Qwen3-VL-4B (\(+0.39\) points; App.~\ref{app:srcthresh}). Unlike a scalar threshold, normalizing by the per-query interval improves global ranking directly, lifting InternVL3.5-8B's mAUROC from \(0.7971\) to \(0.8347\) (\(+0.0376\) vs.\ \(+0.0019\) on Qwen3-VL-4B).